\pdfoutput=1
\documentclass{article}

 \usepackage[main, final]{neurips_2026}

\usepackage[utf8]{inputenc} %
\usepackage[T1]{fontenc}    %
\usepackage{hyperref}       %
\usepackage{url}            %
\usepackage{booktabs}       %
\usepackage{amsfonts}       %
\usepackage{nicefrac}       %
\usepackage{microtype}      %
\usepackage{xcolor}         %
\usepackage{graphicx}
\usepackage{subcaption}
\usepackage{siunitx}
\usepackage{colortbl}      %
\usepackage{amsmath}
\usepackage{amssymb}
\usepackage{mathtools}
\usepackage{amsthm}
\usepackage{tabularx}
\definecolor{lm_purple_low}{RGB}{240,240,248}
\definecolor{lm_purple}{RGB}{227,227,240}
\definecolor{lm_purple_mid}{RGB}{233,222,254}
\definecolor{lm_red}{RGB}{230,36,43}
\definecolor{cblue}{rgb}{0.21,0.49,0.74}
\usepackage{booktabs,multirow}
\usepackage{stfloats}
\theoremstyle{plain}
\newtheorem{theorem}{Theorem}[section]

\newtheorem{lemma}[theorem]{Lemma}

\theoremstyle{definition}
\newtheorem{definition}[theorem]{Definition}
\newtheorem{assumption}[theorem]{Assumption}
\theoremstyle{remark}

\usepackage[capitalize,noabbrev]{cleveref}
\usepackage{wrapfig}
\usepackage[normalem]{ulem}
\usepackage[textsize=tiny]{todonotes}
\def \ie{\emph{i.e.}}

\def \pa{\mathbf{A}}

\title{Trajectory-Consistent Diffusion Policies for Offline Reinforcement Learning}

\author{%
  Yichao Fu\textsuperscript{*} \\
  Zhejiang University \\
  \texttt{fuyichao@zju.edu.cn}
  \And
  Shangde Gao\textsuperscript{*$\S$} \\
  Zhejiang University \\
  \texttt{gaosde@zju.edu.cn}
  \And
  Zhuoling Li \\
  Lancaster University \\
  \texttt{z.li81@lancaster.ac.uk}
  \AND
  Wen Wang \\
  Zhejiang University \\
  \texttt{wwenxyz@zju.edu.cn}
  \And
  Shangqi Gao \\
  University of Cambridge \\
  \texttt{sg2162@cam.ac.uk}
  \And
  Ke Liu\textsuperscript{$\dagger$} \\
  Zhejiang University \\
  \texttt{lk2017@zju.edu.cn}
}

\begin{document}

\maketitle
\begingroup
\renewcommand{\thefootnote}{\fnsymbol{footnote}}

\footnotetext[1]{Equal contribution.}

\footnotetext[2]{Corresponding author.}

\footnotetext[4]{Shangde Gao is affiliated with
the Second Affiliated Hospital of Zhejiang University
School of Medicine; Transvascular Implantation Devices
Research Institute and State Key Laboratory of
Transvascular Implantation Devices.}

\endgroup

\setcounter{footnote}{0}

\begin{abstract}
Diffusion policies have emerged as a powerful policy class for offline reinforcement learning (RL) due to their ability to model complex, multimodal action distributions through iterative denoising. 
However, in offline RL, expressivity alone is not enough. Generated actions are supposed to remain within value-reliable regions of the action space to avoid extrapolation error. We find that standard diffusion policies often produce unstable denoising trajectories whose intermediate and final action candidates drift toward weakly supported regions, making critic-guided action selection unreliable and degrading teacher quality for one-step distillation. This issue is particularly pronounced on mixed-quality offline datasets, where suboptimal behaviors amplify trajectory instability.
To address this problem, we propose \textit{T}rajectory \textit{C}onsistency \textit{R}ectification (\textit{TCR}), a framework designed to promote denoising stability during both training and inference. 
At inference time, TCR aggregates locally consistent, high-value action candidates across denoising steps to suppress critic-unreliable outliers. 
During training, it adaptively reweights denoising steps to improve trajectory-level coherence. 
We show that this stabilization provides a more reliable teacher for one-step flow-matching distillation. 
Extensive experiments on D4RL and OGBench show that TCR consistently improves over diffusion-policy baselines, with significant gains in sparse-reward domains like AntMaze and Adroit. Moreover, one-step policies distilled from TCR achieve competitive performance among efficient single-step methods. 
These results suggest that enhancing the temporal consistency of denoising trajectories is a key ingredient for robust diffusion policy in offline  reinforcement learning.
Code is available at: \url{https://github.com/yichaofu/TCR-Diffusion}.
\end{abstract}

\section{Introduction}

Offline reinforcement learning (RL) aims to learn policies from fixed datasets without additional interaction with the environment, making it particularly attractive in domains where online exploration is costly, unsafe, or impractical~\citep{lange2012batch,prudencio2023survey,oh2025discovering}. A central challenge in offline RL is that policy improvement must be achieved under limited data support: actions that deviate excessively from the behavior distribution can receive unreliable value estimates due to extrapolation error, leading to poor decision making~\citep{li2023mahalo,zhu2023diffusion}. Recently, diffusion policies have emerged as a powerful policy class for offline RL, since iterative denoising provides a flexible mechanism for modeling complex and multimodal action distributions~\citep{kang2023efficient,venkatramanreasoning,zhang2024entropy,chi2025diffusion}. This expressive formulation has led to strong empirical performance in continuous control and robotic manipulation, where simple unimodal policies often struggle to capture heterogeneous behaviors.

However, in offline RL, expressive action generation alone is not sufficient. Generated actions are supposed to lie in regions where value estimates are reliable~\citep{bai2025rebalancing}. Standard diffusion-policy training optimizes denoising accuracy at each timestep independently, but does not explicitly constrain the full denoising trajectory to remain within value-reliable regions. 
As a result, the reverse diffusion process may produce unstable action candidates that drift toward weakly supported regions, where critic estimates become unreliable due to extrapolation error~\citep{wang2024diffusion}. 
This issue is particularly pronounced on mixed-quality offline datasets: unstable denoising trajectories can corrupt final action execution and weaken the quality of teacher policies used for one-step distillation. The concern, therefore, is not whether intermediate denoising steps improve monotonically, but whether the denoising trajectory is sufficiently stable and consistent to yield reliable final decisions. Unlike previous methods that use the critic only for final action selection or re-ranking, we argue that the iterative nature of diffusion allows for a more holistic stabilization of the entire denoising path~\citep{hansen2023idql,chen2024boosting}.

To address this problem, we propose \textit{T}rajectory \textit{C}onsistency \textit{R}ectification (\textit{TCR}), a framework that stabilizes diffusion policies during both training and inference. The key idea is to \textit{exploit trajectory-level structure in the reverse diffusion chain rather than relying solely on the final denoising step.} At inference time, TCR aggregates locally consistent, high-value action candidates across denoising steps to suppress critic-unreliable outliers. 
By requiring both high critic values and local temporal agreement, this mechanism effectively filters out candidate actions that might otherwise exploit critic error, thereby promoting more support-consistent behavior without requiring explicit density modeling.
During training, TCR adaptively reweights denoising steps, encouraging the policy to focus on more reliable trajectory segments. In this way, TCR improves not only the quality of the diffusion policy itself, but also the quality of the supervision it provides as a teacher for one-step flow-matching distillation.

We evaluate TCR on standard offline RL benchmarks, including D4RL and OGBench. Across these benchmarks, TCR consistently improves over standard diffusion-policy baselines, with particularly strong gains on sparse-reward and mixed-quality domains such as AntMaze and Adroit. 
Moreover, one-step policies distilled from TCR achieve state-of-the-art performance among efficient single-step methods, showing that trajectory stabilization also improves teacher quality for downstream compression. Together, these results suggest that \emph{enhancing the temporal and value-consistency of denoising trajectories} is a key ingredient for robust and deployable offline diffusion reinforcement learning. 
Our main contributions are summarized as follows:
\begin{itemize}
    \item We revisit the failure mode of diffusion policies in offline RL and argue that the key issue is not merely non-monotonic intermediate behavior but the generation of weakly supported and critic-unreliable action candidates along denoising trajectories.
    \item We propose \textbf{Trajectory Consistency Rectification (TCR)}, a framework that stabilizes diffusion policies through trajectory-level aggregation at inference and adaptive denoising-step rectification during training.
    \item We show that stabilizing denoising trajectories produces a stronger teacher for one-step flow-matching distillation, improving both policy efficiency and final performance.
    \item We demonstrate on D4RL and OGBench that TCR consistently outperforms standard diffusion-policy baselines and achieves state-of-the-art performance after distillation, especially on mixed-quality and sparse-reward tasks.
\end{itemize}

\section{Related Work}

\subsection{Diffusion Policies for Offline RL}

Recent advances have transitioned offline RL from traditional parametric policies to conditional score-based generative modeling~\citep{kang2023efficient,berrueta2024maximum,zhangenergy,Wang_2026_CVPR}. By recasting decision-making as a denoising process, frameworks such as Trajectory Diffuser~\citep{janner2022a}, Decision Diffuser~\citep{ajayconditional}, and Diffusion Policy~\citep{chi2025diffusion} leverage iterative refinement to capture complex multimodal action distributions, effectively mitigating the mode collapse prevalent in Gaussian-based baselines. This empirical success is increasingly supported by theoretical analyses on sample complexity, convergence, and the advantages of score-matching objectives~\citep{wangdiffusion,sunscore}. However, existing methods primarily focus on improving the quality of the final generated action through architectural or conditioning design~\citep{bai2025rebalancing}, while leaving the denoising trajectory itself largely unconstrained. In offline RL, such unconstrained denoising can produce weakly supported action candidates that are difficult for the critic to evaluate them reliably.
Unlike these approaches that primarily regularize the objective or architecture, TCR shifts the focus to the internal dynamics of the reverse diffusion process, ensuring that intermediate states are not just noise transitions but are value-reliable.

\subsection{Policy Distillation and One-Step Policy Learning}

To bridge the gap between the strong expressivity of diffusion policies and the real-time requirements of robotic control, several works have proposed distilling multi-step denoising into efficient one-step policies. OneDP~\citep{wangone} and Consistency Policy~\citep{prasad2024consistency} represent foundational efforts in this direction, respectively leveraging KL-divergence minimization along the diffusion chain and self-consistency constraints to achieve substantial inference acceleration. CED~\citep{zhu2025simple} further introduces an energy-based distillation framework, while Flow Q-learning (FQL)~\citep{park2025flow} trains an expressive one-step RL policy that avoids recursive backpropagation through the sampling process. Despite these advances, such methods largely assume that the diffusion teacher provides stable supervision. Our work challenges this by showing that denoising instability in teachers directly degrades distillation. By using TCR to refine the teacher trajectory, we provide a more consistent target that enables the distilled policy to avoid suboptimal modes captured by standard diffusion.

\subsection{Consistency and Stability in Iterative Models}

Consistency is a central principle in iterative generation and sequential refinement. In robotics, Diffusion Policy~\citep{chi2025diffusion} employs stochastic Langevin dynamics to model complex action manifolds, though at the cost of high inference latency. To improve efficiency, Consistency Policy and related methods enforce self-consistency across different noise levels or solver trajectories~\citep{song2023consistency,ding2024consistency,prasad2024consistency}. However, these approaches mainly emphasize generative efficiency or smoothness. Our work differs by introducing value-aware consistency, where stability is defined not only by the model's self-agreement but also by its alignment with high-value regions supported by the offline dataset. This directly addresses the extrapolation error unique to the offline RL setting.

\section{Method}
\subsection{Problem Setup and Notation}
\paragraph{Offline reinforcement learning setting.}
We consider offline reinforcement learning from a fixed dataset $\mathcal{D} = \{(s_i, \mathbf{a}_{0,i})\}_{i=1}^{N}$, 
where $s \in \mathcal{S}$ denotes the state or observation, and $\mathbf{a}_0 = (a_0, a_1, \dots, a_{H-1}) \in \mathbb{R}^{H \times d}$ denotes a sequence of $H$ continuous actions. 
We define the vectorized representation $\pa_0 := \mathrm{vec}(\mathbf{a}_0) \in \mathbb{R}^{D}$, where $D = Hd$. 
The goal of diffusion policy learning is to model the conditional policy $\pi(\pa_0 \mid s)$ and generate actions by sampling from this distribution at inference time.

\paragraph{Forward diffusion (noising) process.}
Diffusion models introduce a sequence of latent variables $\{\pa_t\}_{t=0}^{T}$ with $\pa_0$ being the clean action chunk, and define a Markov forward process that gradually injects Gaussian noise:
{\small
\begin{equation*}
q(\pa_t \mid \pa_{t-1})
= \mathcal{N}\!\left(\sqrt{\alpha_t}\,\pa_{t-1},\,(1-\alpha_t)I_{D}\right),
\quad t=1,\dots,T.
\end{equation*}}
Here, $\{\alpha_t\}_{t=1}^{T}\subset(0,1)$ is a predefined variance schedule and $I_D$ is the $D\times D$ identity matrix. Let $\bar{\alpha}_t = \prod_{k=1}^{t} \alpha_k$. Marginalizing the forward process yields the closed-form distribution:
\begin{equation}
q(\pa_t \mid \pa_0)
= \mathcal{N}\!\left(\sqrt{\bar{\alpha}_t}\,\pa_0,\,(1-\bar{\alpha}_t)I_{D}\right),
\label{eq:fwd_marginal}
\end{equation}
or equivalently,
\begin{equation}
\pa_t = \sqrt{\bar{\alpha}_t}\,\pa_0 + \sqrt{1-\bar{\alpha}_t}\,\epsilon,
\quad \epsilon \sim \mathcal{N}(0,I_D).
\label{eq:reparam_xt}
\end{equation}

\paragraph{Reverse process (denoising) conditioned on state.}
The diffusion policy defines a learned reverse-time Markov chain conditioned on $s$:
\begin{equation}
    \pi_\theta(\pa_{0:T} \mid s) := \pi(\pa_T)\prod_{t=1}^{T} \pi_\theta(\pa_{t-1} \mid \pa_t, s),
\label{eq:rev_chain}
\end{equation}
with a standard Gaussian prior $\pi(\pa_T)=\mathcal{N}(0,I_D)$. Each reverse transition is modeled as a Gaussian:
\begin{equation*}
\pi_\theta(\pa_{t-1} \mid \pa_t, s)
=
\mathcal{N}\!\left(\mu_\theta(\pa_t,s,t),\,\Sigma_t\right),
\quad \Sigma_t = \sigma_t^2 I_D.
\end{equation*}
where $\mu_\theta$ is a neural network parameterized by $\theta$ and $\sigma_t^2$ is determined by the noise schedule (or learned).

\paragraph{Noise-prediction parameterization.}
We adopt the standard $\epsilon$-prediction parameterization, in which the model predicts the injected noise $\epsilon_\theta = \epsilon_\theta(\pa_t,s,t)$. Then an estimate of the clean action chunk is recovered as
\begin{equation}
\hat{\pa}_0(\pa_t,s,t)
=
\frac{1}{\sqrt{\bar{\alpha}_t}}
\left(\pa_t - \sqrt{1-\bar{\alpha}_t}\,\epsilon_\theta(\pa_t,s,t)\right).
\label{eq:x0_from_eps}
\end{equation}
Under this parameterization, the reverse-process mean can be written as
\begin{equation}
\mu_\theta(\pa_t,s,t)
=
\frac{1}{\sqrt{\alpha_t}}
\left(
\pa_t - \frac{1-\alpha_t}{\sqrt{1-\bar{\alpha}_t}}
\,\epsilon_\theta(\pa_t,s,t)
\right).
\label{eq:mu_from_eps}
\end{equation}

\begin{figure*}[t!]
    \centering
    \includegraphics[width=0.93\textwidth]{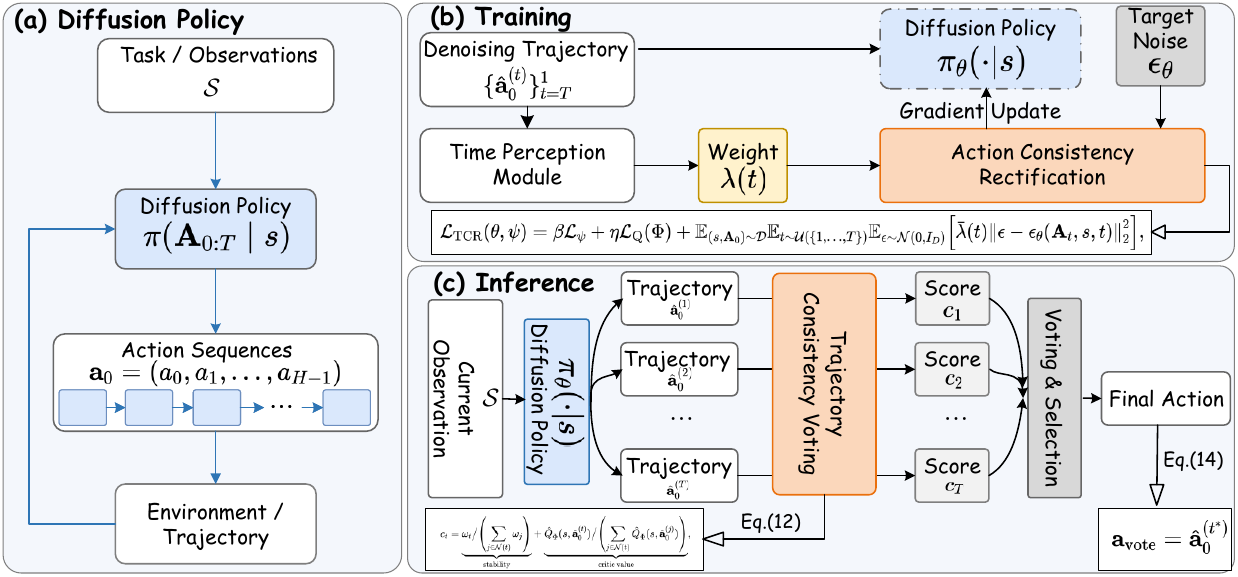}
    \caption{Temporal Consistency Rectification framework Overview. Our framework consists of two main components: The action consistency rectification module for training and the temporal consistency voting module for inference.}
    \label{fig:main}
\end{figure*}

\paragraph{Training objective.}
Diffusion policies are trained to maximize the conditional log-likelihood $\log p_\theta(\pa_0 \mid s)$ via a variational lower bound. In practice, this results in the denoising score-matching objective:
\begin{equation}
\begin{split}
\mathcal{L}_{\mathrm{DP}}(\theta)
&= \mathbb{E}_{(s,\pa_0)\sim\mathcal{D}}
   \ \mathbb{E}_{t\sim \mathcal{U}(\{1,\dots,T\})} %
\mathbb{E}_{\epsilon\sim \mathcal{N}(0,I_D)}
   \left[
   \left\|
   \epsilon - \epsilon_\theta(\pa_t,s,t)
   \right\|_2^2
   \right],
\end{split}
\label{eq:dp_loss}
\end{equation}
where $\pa_t$ is obtained using Eq.~\eqref{eq:reparam_xt}. Optionally, timestep weights $\lambda(t)$ can be incorporated:
\begin{equation}
\mathcal{L}_{\mathrm{DP}}(\theta)
=
\mathbb{E}_{(s,\pa_0),t,\epsilon}
\left[
\lambda(t)
\left\|
\epsilon - \epsilon_\theta(\pa_t,s,t)
\right\|_2^2
\right].
\label{eq:weighted_dp_loss}
\end{equation}
\paragraph{Sampling and policy execution.}
At inference time, given a state $s$, the diffusion policy samples from $\pi_\theta(\cdot \mid s)$ by running the reverse chain. We initialize $\pa_T \sim \mathcal{N}(0,I_D)$, and for $t=T,T-1,\dots,1$, sample
\[
\pa_{t-1}=\mu_\theta(\pa_t,s,t) + \sigma_t z, \qquad z\sim\mathcal{N}(0,I_D).
\]
The final sample $\pa_0$ is reshaped into $\mathbf{a}_0 = \mathrm{unvec}(\pa_0)$. In receding-horizon control, only the first action $a_0$ is executed, and the policy replans at the next environment step.

\paragraph{Problem Definition.}
Given denoising trajectories $\{\pa_t\}_{t=T}^{0}$ generated by the diffusion policy for a state $s$, we define the intermediate decoded action estimates and denoising-trajectory instability as:

\begin{definition}[Intermediate Decoded Actions]
\label{def:intermediate_actions}
Conditioned on the state $s$ and the current noisy sample $\pa_t$ at diffusion timestep $t$, we define the \textit{intermediate decoded action estimate} $\hat{\pa}_0^{(t)}$ as the clean action reconstructed directly from $\pa_t$ via the noise predictor $\epsilon_\theta$:
\begin{equation*}
\begin{split}
    \hat{\pa}_0^{(t)} &:= \hat{\pa}_0(\pa_t,s,t) %
    = \frac{1}{\sqrt{\bar{\alpha}_t}}
    \left(\pa_t - \sqrt{1-\bar{\alpha}_t}\,\epsilon_\theta(\pa_t,s,t)\right),
\end{split}
\quad t=1,\dots,T.
\end{equation*}
The corresponding action chunks are denoted by $\hat{\mathbf{a}}_0^{(t)}=\mathrm{unvec}(\hat{\pa}_0^{(t)})$. Collectively, $\{\hat{\mathbf{a}}_0^{(t)}\}_{t=1}^{T}$ forms a denoising-time trajectory of action predictions.
\end{definition}

\begin{definition}[Denoising-Trajectory Instability]
\label{def:oscillation}
Given a state $s$, let $\{\hat{\mathbf{a}}_0^{(t)}\}_{t=1}^{T}$ be the sequence of intermediate decoded actions. We define \textit{denoising-trajectory instability} as the variance in action quality and support across denoising steps, formally characterized by the fluctuation $\mathcal{V} = \frac{1}{T-1} \sum_{t=1}^{T-1} \|\hat{\mathbf{a}}_0^{(t+1)} - \hat{\mathbf{a}}_0^{(t)}\|^2$ and the sensitivity of $Q_\Phi(s, \hat{\mathbf{a}}_0^{(t)})$ to the timestep $t$. This phenomenon causes action candidates to vary substantially in their local consistency, making final selection sensitive to denoising dynamics. 
\end{definition}
In offline RL, this is particularly problematic when actions drift toward weakly supported regions where critic estimates can become unreliable.
Therefore, our goal is therefore not to enforce strict monotonic improvement across all denoising steps, but to \textit{stabilize the denoising trajectory to ensure that the resulting action candidates remain within behaviorally-consistent and value-reliable regions.} By suppressing fluctuations in the action sequence, we aim to mitigate the risk of the policy exploiting unreliable critic estimates in weakly-supported regions.

\subsection{Trajectory Consistency Rectification}
\label{sec:tcr}

To mitigate the denoising-trajectory instability defined in Definition~\ref{def:oscillation}, we propose \textit{T}rajectory \textit{C}onsistency \textit{R}ectification (\textit{TCR}), as shown in Fig.~\ref{fig:main}. TCR stabilizes the denoising trajectory $\{\hat{\mathbf{a}}_0^{(t)}\}_{t=1}^{T}$ generated by the diffusion policy through two complementary components: (i) \emph{Trajectory Consistency Voting}, which aggregates locally stable and high-value predictions from multiple timesteps at inference time; and (ii) \emph{Action Consistency Rectification}, which adaptively reweights the training loss toward more reliable denoising steps.

\subsubsection{Action Consistency Rectification}
\label{sec:rect}

To improve denoising stability during training, we introduce an \textit{Action Consistency Rectification} module that reweights the diffusion loss at each timestep. Specifically, we modify the timestep weights $\lambda(t)$ in Eq.~\eqref{eq:weighted_dp_loss} so that the model focuses more on reliable denoising steps. Concretely, we estimate the weights with a small neural network $f_\psi: \mathbb{R}^D \times \mathcal{S} \times \{1,\dots,T\} \to \mathbb{R}^+$, parameterized by $\psi$, which takes as input the noisy action $\pa_t$, state $s$, and timestep $t$, and outputs a positive weight:
\begin{equation}
    \lambda(t) = f_\psi(\pa_t, s, t).
    \label{eq:weight_network}
\end{equation}
To avoid trivial solutions, \ie assigning zero weights to all timesteps, we normalize the weights within each training batch:
\begin{equation}
    \bar{\lambda}(t) = \frac{\lambda(t)}{\sum_{j=1}^{B} \lambda(j)},
    \label{eq:normalized_weight}
\end{equation}
where $B$ is the batch size. We additionally introduce a regularization term
\begin{equation}
    \mathcal{L}_{\psi} = -\mathbb{E}_{(s,\pa_0),t,\epsilon}
    \left[\log \lambda(t)\right],
    \label{eq:weight_reg}
\end{equation}
which prevents weight collapse and encourages informative timestep reweighting.

We further introduce a value function $Q_\Phi(s,a)$, parameterized by $\Phi$, to estimate action quality. The critic is trained on the offline dataset $\mathcal{D}$ using the standard Bellman error:
{\small
\begin{equation*}
    \mathcal{L}_{\mathrm{Q}}(\Phi)
    =
    \mathbb{E}_{(s,a,r,s')\sim\mathcal{D}}
    \left(
    r + \gamma \max_{a'} Q_{\bar{\Phi}}(s',a') - Q_\Phi(s,a)
    \right)^2,
\end{equation*}}
where $\bar{\Phi}$ denotes the parameters of a target network updated via exponential moving average.

The overall training objective for the diffusion policy with TCR is
{\small
\begin{equation*}
\begin{split}
    \mathcal{L}_{\mathrm{TCR}}(\theta, \psi)
    &= \beta \mathcal{L}_{\psi} + \eta \mathcal{L}_{\mathrm{Q}}(\Phi) %
     + \mathbb{E}_{(s,\pa_0)\sim\mathcal{D}}
    \mathbb{E}_{t\sim \mathcal{U}(\{1,\dots,T\})}
    \mathbb{E}_{\epsilon\sim \mathcal{N}(0,I_D)}
    \left[
    \bar{\lambda}(t)
    \left\|
    \epsilon - \epsilon_\theta(\pa_t,s,t)
    \right\|_2^2
    \right],
\end{split}
\label{eq:tcr_loss}
\end{equation*}}
where $\beta > 0$ and $\eta > 0$ are hyperparameters. This rectification mechanism reduces the influence of unstable denoising steps and encourages the learned policy to follow more support-consistent trajectory segments.

\subsubsection{Trajectory Consistency Voting}
\label{sec:voting}

The core intuition of TCR is that a reliable diffusion process should produce locally consistent predictions of $\mathbf{a}_0$ across neighboring denoising steps. We therefore measure the reliability of the intermediate prediction $\hat{\mathbf{a}}_0^{(t)}$ by its agreement with predictions in a local trajectory neighborhood. Let
\[
\mathcal{N}(t) = \{j \in \{1, \dots, T\} \mid |t - j| \le k\}
\]
denote a trajectory window of size $2k+1$ centered at $t$. We compute a non-normalized consistency score $\omega_t$ for each timestep:
\begin{equation}
    \omega_t = \sum_{j \in \mathcal{N}(t)} \mathcal{K}\left(\hat{\mathbf{a}}_0^{(t)}, \hat{\mathbf{a}}_0^{(j)}\right)\cdot w_t,
    \label{eq:raw_weight}
\end{equation}
where $\mathcal{K}(\mathbf{u}, \mathbf{v}) = \exp(-\|\mathbf{u} - \mathbf{v}\|_2^2 / \gamma^2)$ is a Gaussian kernel with bandwidth $\gamma$. A high $\omega_t$ indicates that the prediction at step $t$ is stable and agrees with its neighboring denoising steps. Here $w_t$ denotes a trajectory weight used to emphasize certain timesteps, e.g., later steps that are closer to the final output:
\begin{equation*}
    w_t = \frac{\mathcal{G}(t)}{\sum_{j \in \mathcal{N}(t)}\mathcal{G}(j)},
\end{equation*}
where $\mathcal{G}(t) = \exp\left(\alpha \cdot \frac{t}{T-1}\right)$ is an exponential function with temperature parameter $\alpha$.

Crucially, to combine local consistency with action quality, we use a normalized critic value to avoid issues with task-specific reward scales or negative values. The final score $c_t$ for timestep $t$ is defined as:
\begin{equation}
    c_t =
    \frac{\omega_t}{\sum_{j\in \mathcal{N}(t)} \omega_j}
    +
    \frac{\hat{Q}_\Phi(s, \hat{\mathbf{a}}_0^{(t)})}{\sum_{j\in \mathcal{N}(t)} \hat{Q}_\Phi(s, \hat{\mathbf{a}}_0^{(j)})},
    \label{eq:final_score_temp}
\end{equation}
where $\hat{Q}_\Phi(s, a)$ represents the critic value after a min-max normalization over the candidates in the current trajectory:
\begin{equation}
\hat{Q}_\Phi(s, a) = \frac{Q_\Phi(s, a) - \min_{j} Q_\Phi(s, \hat{\mathbf{a}}_0^{(j)})}{\max_{j} Q_\Phi(s, \hat{\mathbf{a}}_0^{(j)}) - \min_{j} Q_\Phi(s, \hat{\mathbf{a}}_0^{(j)}) + \delta_{{norm}}}.
\end{equation}
where \(\delta_{{norm}} > 0\) is a small constant for numerical stability. The normalized aggregation ensures that the voting process is robust to the absolute magnitude of $Q$ and focuses on relative action quality.
Finally, the trajectory-voted action is
\begin{equation}
    \mathbf{a}_{\text{vote}} = \hat{\mathbf{a}}_0^{(t^*)},
    \quad \text{where} \quad
    t^* = \arg\max_{t=1,\dots,T} c_t.
    \label{eq:vote}
\end{equation}
The voting mechanism suppresses critic-unreliable outliers caused by stochastic denoising and favors action candidates that are both locally stable and highly valued.

\subsection{Distillation to One-Step Policies}
\label{sec:distill}

To further improve inference efficiency, we distill the TCR-enhanced diffusion policy into a one-step flow-matching policy.
Previous works have shown that flow-matching policies can effectively approximate diffusion policies while enabling single-step action generation. However, the instability of standard diffusion policies often leads to suboptimal distillation targets. By first stabilizing the diffusion policy with TCR, we obtain a more reliable teacher for one-step policy learning.

To distill the TCR diffusion policy into the flow-matching policy, we generate high-quality action targets using the trajectory-voted action $\mathbf{a}_{\text{vote}}$ from Section~\ref{sec:voting}. Flow-matching policies model the conditional distribution $p_\phi(\pa_0 \mid s)$ directly, allowing for single-step action generation without iterative denoising. We parameterize the flow-matching policy with a neural network $\phi$ and train it to minimize
\begin{equation*}
\mathcal{L}_{\mathrm{FM}}(\phi)
=
\mathbb{E}_{(s,\pa_0)\sim\mathcal{D},\,z\sim\mathcal{N}(0,I_D)}
\left[
\left\|\pa_{\text{vote}} - \mu_\phi(s, z)\right\|_2^2
\right],
\label{eq:fm_loss}
\end{equation*}
where $\pa_{\text{vote}} := \mathrm{vec}(\mathbf{a}_{\text{vote}})$ and $\mu_\phi(s, z)$ is the flow-matching model's prediction given state $s$ and noise $z \sim \mathcal{N}(0, I_D)$. In this way, the student policy learns from cleaner and more stable supervision, which leads to better one-step policy performance.

Theoretical analysis of TCR as support regularization in offline RL is provided in Appendix~\ref{app:theory}.

\section{Experiments}

We conduct extensive experiments on D4RL and OGBench to evaluate the effectiveness of TCR in offline RL. Our evaluation focuses on three aspects: overall diffusion-policy performance, teacher quality for one-step distillation, and generalization across diverse datasets and environments. Across both benchmarks, TCR consistently improves over standard diffusion-policy baselines, with particularly strong gains on sparse-reward and mixed-quality tasks such as AntMaze and Adroit.

\begin{table}[t]
\centering
\caption{\textbf{Normalized scores on D4RL benchmarks.}
Normalized scores across standard, transformer-based,
and generative policies. Best results are highlighted
in \textbf{bold}.}
\label{tab:d4rl_results_sota_filtered_headers}

\begingroup
\small
\setlength{\tabcolsep}{2.5pt}
\renewcommand{\arraystretch}{1.12}

\begin{tabular*}{\textwidth}{
@{\extracolsep{\fill}}
l*{12}{c}
@{}
}
\toprule
& \multicolumn{3}{c}{\textbf{Standard}}
& \multicolumn{3}{c}{\textbf{Transformer}}
& \multicolumn{6}{c}{\textbf{Generative}} \\
\cmidrule(lr){2-4}
\cmidrule(lr){5-7}
\cmidrule(lr){8-13}

\textbf{Task}
& \textbf{CQL} & \textbf{IQL} & \textbf{TD3+BC}
& \textbf{DT} & \textbf{GDT} & \textbf{QT}
& \textbf{DD} & \textbf{IDQL} & \textbf{SRPO}
& \textbf{FQL} & \textbf{DP} & \textbf{Ours} \\
\midrule

\rowcolor{gray!20}
\multicolumn{13}{l}{\textit{\textbf{Gym Locomotion Tasks}}} \\

\rowcolor{gray!10}
\multicolumn{13}{l}{\textit{Medium-Expert}} \\
HalfCheetah & 91.6 & 86.7 & 90.7 & 86.8 & 93.2 & 93.2 & 90.6 & 94.4 & 92.2 & 91.5 & 73.2 & \textbf{110.1} \\
Hopper & 105.4 & 91.5 & 98.0 & 107.6 & 111.1 & 113.0 & 111.8 & 105.3 & 100.1 & 73.6 & 92.7 & \textbf{113.4} \\
Walker2d & 108.8 & 109.6 & 110.1 & 108.1 & 107.7 & 112.0 & 108.8 & 111.6 & \textbf{114.0} & 101.4 & 108.5 & \textbf{114.0} \\

\addlinespace[0.15em]
\rowcolor{gray!10}
\multicolumn{13}{l}{\textit{Medium}} \\
HalfCheetah & 49.2 & 47.4 & 48.4 & 42.6 & 42.9 & 51.0 & 49.1 & 49.7 & 60.4 & 58.6 & 42.5 & \textbf{61.0} \\
Hopper & 69.4 & 66.3 & 59.3 & 67.6 & 77.1 & 99.6 & 79.3 & 63.1 & 95.5 & 55.0 & 57.5 & \textbf{103.3} \\
Walker2d & 83.0 & 78.3 & 83.7 & 74.0 & 76.5 & 87.2 & 82.5 & 80.2 & 84.4 & 43.0 & 71.1 & \textbf{90.0} \\

\addlinespace[0.15em]
\rowcolor{gray!10}
\multicolumn{13}{l}{\textit{Medium-Replay}} \\
HalfCheetah & 45.5 & 44.2 & 44.6 & 36.6 & 40.5 & 48.8 & 39.3 & 45.1 & 51.4 & 51.9 & 38.9 & \textbf{52.7} \\
Hopper & 95.0 & 94.7 & 60.9 & 82.7 & 85.3 & 102.1 & 100.0 & 82.4 & 101.2 & 40.0 & 35.9 & \textbf{103.3} \\
Walker2d & 77.2 & 73.9 & 81.8 & 79.4 & 77.5 & 97.8 & 75.0 & 79.8 & 84.6 & 43.0 & 46.6 & \textbf{100.7} \\

\rowcolor{lm_purple_low}[2.5pt][3pt]
\textbf{Gym Average}
& 80.6 & 77.0 & 75.3 & 76.2 & 79.1 & 89.4
& 81.8 & 79.1 & 87.1 & 62.0 & 63.0 & \textbf{94.3} \\

\midrule
\rowcolor{gray!20}
\multicolumn{13}{l}{\textit{\textbf{Adroit Tasks}}} \\

Pen-cloned & 39.2 & 37.3 & 26.5 & 75.8 & 86.2 & 85.8 & 42.8 & 64.0 & 61.0 & 74.0 & 87.6 & \textbf{94.0} \\
Hammer-cloned & 2.1 & 2.1 & 0.3 & 3.0 & 8.9 & 11.8 & 1.7 & 2.0 & 2.0 & 11.0 & 0.7 & \textbf{15.1} \\

\rowcolor{lm_purple_low}[2.5pt][3pt]
\textbf{Adroit Average}
& 20.7 & 19.7 & 13.4 & 39.4 & 47.6 & 48.8
& 22.3 & 33.0 & 31.5 & 42.5 & 44.2 & \textbf{54.6} \\

\midrule
\rowcolor{gray!20}
\multicolumn{13}{l}{\textit{\textbf{AntMaze Tasks}}} \\

AntMaze-U & 74.0 & 87.5 & 78.6 & 59.2 & 76.0 & 76.0 & 73.1 & 93.8 & 97.1 & 96.0 & 62.0 & \textbf{100.0} \\
AntMaze-U-D & 84.0 & 62.2 & 71.4 & 53.0 & 69.0 & 69.0 & 49.2 & 62.0 & 82.1 & 89.0 & 62.0 & \textbf{98.0} \\
AntMaze-M-D & 53.7 & 70.0 & 3.0 & 0.0 & 6.0 & 0.0 & 24.6 & 83.5 & 75.0 & 71.0 & 0.0 & \textbf{86.0} \\
AntMaze-L-D & 14.9 & 47.5 & 0.0 & 0.0 & 0.0 & 0.0 & 7.5 & 56.4 & 53.6 & 83.0 & 0.0 & \textbf{94.0} \\

\rowcolor{lm_purple_low}[2.5pt][3pt]
\textbf{AntMaze Average}
& 56.6 & 66.8 & 38.3 & 28.1 & 37.8 & 36.3
& 38.6 & 73.9 & 77.0 & 84.8 & 31.0 & \textbf{94.5} \\

\bottomrule
\end{tabular*}

\endgroup
\end{table}

\subsection{Experimental Setup}
\paragraph{Datasets.}
We mainly evaluate our method on the \textit{D4RL} benchmark~\citep{fu2020d4rl} and OGBench~\citep{park2024ogbench}, which cover diverse offline RL settings with varying data quality, reward sparsity, and action complexity. 

\paragraph{Evaluation metrics.}
We report the normalized score for D4RL, where $100$ indicates expert-level performance, while a score of $0$ corresponds to random behavior. For OGBench, we follow the standard benchmark protocol and report the corresponding task performance scores.  

\paragraph{Compared approaches.}
We compare TCR diffusion policies and distilled one-step policies against three classes of baselines:
\textit{standard offline RL methods}, including CQL~\citep{kumar2020conservative}, IQL~\citep{kostrikovoffline}, and TD3+BC~\citep{fujimoto2021minimalist};
\textit{transformer-based methods}, including DT~\citep{chen2021decision}, GDT~\citep{hu2023graph}, and QT~\citep{hu2024q};
\textit{generative-policy methods}, including DD~\citep{ajayconditional}, IDQL~\citep{hansen2023idql}, SRPO~\citep{chenscore}, FQL~\citep{park2025flow}, and standard Diffusion Policy (DP)~\citep{chi2025diffusion}.

\subsection{Main Results on Offline RL Benchmarks}

\subsubsection{Comparison with Previous Methods}

TCR consistently achieves superior performance over standard diffusion policies and strong offline RL baselines across different tasks and datasets as shown in Table~\ref{tab:d4rl_results_sota_filtered_headers}. In particular, our method achieves a Gym average of $94.3$, compared with $63.0$ for standard Diffusion Policy, $62.0$ for FQL, and $87.1$ for SRPO. On Adroit, TCR reaches an average score of $54.6$, outperforming DP ($44.2$), FQL ($42.5$), and QT ($48.8$). On AntMaze, TCR obtains an average of $94.5$, substantially improving over DP ($31.0$), IDQL ($73.9$), SRPO ($77.0$), and FQL ($84.8$). These results show that stabilizing denoising trajectories provides a robust benefit beyond architectural expressivity alone, especially in domains where support mismatch and critic unreliability are severe. 

\paragraph{Comparison with diffusion policies.}
TCR substantially improves diffusion-based policies by stabilizing denoising trajectories and producing more reliable action candidates during inference. On Gym locomotion tasks, our method achieves $110.1$, $113.4$, and $114.0$ on the three medium-expert tasks, and further reaches $61.0$, $103.3$, and $90.0$ on the medium tasks. On the more difficult medium-replay tasks, TCR still improves over DP by a large margin, e.g., from $38.9$ to $52.7$ on HalfCheetah, from $35.9$ to $103.3$ on Hopper, and from $46.6$ to $100.7$ on Walker2d. Similar gains are observed on AntMaze, where TCR achieves $100.0$, $98.0$, $86.0$, and $94.0$ on the reported tasks, and on Adroit, where it improves substantially over standard diffusion baselines in both cloned and human settings.

\paragraph{Comparison with one-step methods.}
The distilled one-step flow-matching policies derived from TCR-enhanced diffusion teachers also exhibit strong performance. As shown in Table~\ref{tab:d4rl_results_sota_filtered_headers}, the final one-step policies achieve state-of-the-art results compared with strong efficient-policy baselines such as QT and FQL (The \textit{Ours} column denotes the final distilled one-step policy derived from the TCR-enhanced diffusion teacher). This is especially clear on challenging tasks where the quality of teacher supervision is critical. These results indicate that stabilizing the diffusion teacher with TCR not only improves the multi-step diffusion policy itself, but also enhances downstream one-step policy learning by providing cleaner and more reliable supervision. 

For more results on additional tasks, please refer to Appendix~\ref {app:add_res}.

\begin{table}[t]
\centering
\caption{\textbf{Comparison on OGBench benchmarks.}
Best and second-best results are highlighted
in bold and underlined, respectively.}
\label{tab:ogbench_subset}

\begingroup
\small
\setlength{\tabcolsep}{3pt}
\renewcommand{\arraystretch}{1.12}

\begin{tabularx}{\textwidth}{
    @{}
    >{\hsize=1.8\hsize\raggedright\arraybackslash}X
    *{5}{>{\hsize=0.84\hsize\centering\arraybackslash}X}
    @{}
}
\toprule
& \multicolumn{4}{c}{\textbf{Diffusion Baselines}}
& \textbf{Proposed} \\
\cmidrule(lr){2-5}
\cmidrule(lr){6-6}

\textbf{Task Name}
& \textbf{IDQL}
& \textbf{SRPO}
& \textbf{CAC}
& \textbf{DP}
& \textbf{Ours} \\
\midrule

\rowcolor{gray!10}
\multicolumn{6}{l}{\textit{Maze Navigation}} \\

AntMaze (Large) & 0 & 0 & \underline{42} & 2 & \textbf{96} \\
AntMaze (Giant) & 0 & 0 & 0 & 0 & \textbf{12} \\
HumanoidMaze (Med) & 1 & 0 & \textbf{38} & 2 & \underline{34} \\
HumanoidMaze (Large) & 0 & 0 & \underline{1} & 0 & \textbf{2} \\

\addlinespace[0.15em]
\rowcolor{gray!10}
\multicolumn{6}{l}{\textit{Manipulation \& Scene}} \\

Cube (Single) & \underline{96} & 82 & 80 & 70 & \textbf{99} \\
Cube (Double) & 7 & \textbf{16} & 0 & 0 & \underline{10} \\
Scene (Single) & 33 & 2 & \underline{50} & 4 & \textbf{88} \\

\addlinespace[0.15em]
\rowcolor{gray!10}
\multicolumn{6}{l}{\textit{High-Dim Puzzles}} \\

Puzzle ($3\times3$) & \underline{2} & 0 & 0 & 0 & \textbf{36} \\
Puzzle ($4\times4$) & \underline{26} & 7 & 1 & 2 & \textbf{40} \\

\bottomrule
\end{tabularx}

\endgroup
\end{table}
\subsubsection{Generalization of TCR}

To further validate the robustness and generalization capability of TCR, we evaluate it on \textit{OGBench}~\citep{park2024ogbench}, which contains a diverse collection of tasks with complex dynamics. As shown in Table~\ref{tab:ogbench_subset}, our method consistently outperforms diffusion-policy baselines across navigation, manipulation, and puzzle tasks. 

For example, on the reported single-task subset, TCR improves over DP from $2$ to $96$ on AntMaze (Large), from $2$ to $34$ on HumanoidMaze (Medium), from $70$ to $99$ on Cube (Single), from $4$ to $88$ on Scene (Single), and from $0$ to $36$ and $2$ to $40$ on Puzzle ($3\times3$) and ($4\times4$), respectively.

These gains show that the benefits of TCR are not tied to a specific benchmark, but reflect a broader principle: improving denoising-trajectory stability leads to more support-consistent and value-reliable policy generation. 

\subsubsection{Ablation Study}

To isolate the contributions of the two components in TCR, we conduct a detailed ablation study on Adroit, as shown in Table~\ref{tab:adroit_ablation_final}. Both Consistency Voting (CV) and Consistency Rectification (CR) individually improve over the standard Diffusion Policy baseline, while their combination yields the strongest teacher performance. Averaged across Adroit tasks, DP obtains $50.8$, DP+CV improves to $53.0$, DP+CR to $52.5$, and the full DP+TCR to $55.9$. This shows that inference-time aggregation and training-time rectification are complementary rather than redundant. 

A particularly notable finding is that the final distilled one-step policy (\textit{Ours}) frequently outperforms its teacher (DP+TCR). %
This suggests that the distillation process is not merely compressing the teacher, but can further refine it by learning from trajectory-voted targets that filter out unstable and low-quality denoising outputs.

\begin{table*}[t]
\centering
\caption{\textbf{Normalized scores on Adroit benchmarks.}
Comparison with baseline methods and ablations on Human,
Cloned, and Expert tasks.
Best and second-best results are highlighted in
\textbf{bold} and underlined, respectively.}
\label{tab:adroit_ablation_final}

\begingroup
\small
\sisetup{detect-weight=true, mode=text}
\setlength{\tabcolsep}{2pt}
\renewcommand{\arraystretch}{1.12}

\begin{tabularx}{\textwidth}{
    @{}
    >{\raggedright\arraybackslash}X
    S[table-format=3.1]
    S[table-format=3.1]
    S[table-format=3.1]
    S[table-format=3.1]
    S[table-format=3.2]
    S[table-format=3.2]
    S[table-format=3.2]
    S[table-format=3.2]
    S[table-format=3.2]
    @{}
}
\toprule
& \multicolumn{4}{c}{\textbf{Baselines}}
& \multicolumn{5}{c}{\textbf{Ablation \& Ours}} \\
\cmidrule(lr){2-5}
\cmidrule(lr){6-10}

\textbf{Task}
& {\textbf{IDQL}}
& {\textbf{SRPO}}
& {\textbf{CAC}}
& {\textbf{FQL}}
& {\textbf{DP}}
& {\textbf{DP+CV}}
& {\textbf{DP+CR}}
& {\textbf{DP+TCR}}
& {\textbf{Ours}} \\
\midrule

\rowcolor{gray!10}
\multicolumn{10}{l}{\textit{\textbf{Adroit Tasks: Human}}} \\

Pen
& 76.0 & 69.0 & 64.0 & 53.0
& 77.95 & 81.79 & 82.84
& \underline{\tablenum{101.73}} & \bfseries 101.88 \\

Hammer
& 1.0 & 1.0 & 2.0 & 3.0
& 2.39 & 2.56 & \underline{\tablenum{6.17}}
& 3.25 & \bfseries 6.25 \\

Door
& \underline{\tablenum{6.0}} & 3.0 & 5.0 & 0.0
& 2.61 & 3.69 & 3.64
& 4.26 & \bfseries 6.27 \\

Relocate
& 0.0 & 0.0 & 0.0 & 0.0
& 0.31 & 0.32 & 0.13
& \underline{\tablenum{0.54}} & \bfseries 0.68 \\

\addlinespace[0.15em]

\rowcolor{gray!10}
\multicolumn{10}{l}{\textit{\textbf{Adroit Tasks: Cloned}}} \\

Pen
& 64.0 & 61.0 & 56.0 & 74.0
& 69.72 & 79.17 & 71.22
& \underline{\tablenum{80.13}} & \bfseries 94.05 \\

Hammer
& 2.0 & 2.0 & 1.0 & \underline{\tablenum{11.0}}
& 0.66 & 2.69 & 0.55 & 2.99
& \bfseries 15.12 \\

Door
& 0.0 & \bfseries 3.0 & 2.0 & 0.0
& 1.90 & 0.37 & 0.72 & 1.12
& \underline{\tablenum{2.89}} \\

Relocate
& 0.0 & 0.0 & 0.0 & 0.0
& 0.02 & 0.14 & 0.15
& \underline{\tablenum{0.17}} & \bfseries 0.22 \\

\addlinespace[0.15em]

\rowcolor{gray!10}
\multicolumn{10}{l}{\textit{\textbf{Adroit Tasks: Expert}}} \\

Pen
& \bfseries 152.0 & 140.0 & 103.0 & 142.0
& 119.23 & 126.30 & 125.77 & 133.94
& \underline{\tablenum{147.85}} \\

Hammer
& 125.0 & \underline{\tablenum{127.0}}
& 92.0 & 125.0
& 123.93 & 125.19 & 125.23 & 126.71
& \bfseries 130.25 \\

Door
& 105.0 & 105.0 & 98.0 & 104.0
& 104.91 & 105.39 & 105.29
& \underline{\tablenum{105.90}}
& \bfseries 106.15 \\

Relocate
& 107.0 & 106.0 & 93.0 & 107.0
& 105.51 & 108.42 & 108.28
& \underline{\tablenum{110.05}}
& \bfseries 113.15 \\

\midrule

\rowcolor{lm_purple_low}
\textbf{Average}
& 53.2 & 51.4 & 43.0 & 51.6
& 50.8 & 53.0 & 52.5
& \underline{\tablenum{55.9}}
& \bfseries 60.4 \\

\bottomrule
\end{tabularx}

\endgroup
\end{table*}

\subsection{Stability and Efficiency Analysis}

We further analyze TCR from two practical perspectives: denoising-trajectory stability and inference efficiency. Across denoising steps, standard Diffusion Policy exhibits substantial fluctuation in success rate, indicating that intermediate decoded actions can vary significantly in quality along the reverse diffusion chain. In contrast, TCR yields a more stable trajectory with both higher success rates and smaller fluctuations over a broader range of denoising steps. Quantitatively, the standard deviation of success rates over the last 50 denoising steps decreases from $0.1157$ for standard DP to $0.0884$ for DP+TCR, showing that TCR effectively suppresses large performance fluctuations without requiring strict monotonic improvement at every step.

We also evaluate the computational overhead of TCR. The batch inference time changes only from $8.467$ ms for DP to $8.665$ ms for DP+TCR at batch size $256$, indicating only a marginal overhead. In contrast, the distilled one-step student requires only $0.208$ ms per batch, achieving about $40.72\times$ speedup over the original diffusion policy. These results suggest that TCR improves stability and policy quality while maintaining practical inference efficiency.

\section{Conclusion}
In this work, we investigate denoising-trajectory instability in diffusion policies for offline RL. Rather than requiring monotonic improvement, we propose \textit{Trajectory Consistency Rectification} (TCR) to enhance the temporal consistency and value-reliability of the full denoising path. TCR stabilizes diffusion policies through adaptive loss rectification during training and trajectory-level consistency voting at inference. Experiments on D4RL and OGBench demonstrate that TCR significantly outperforms standard diffusion baselines, particularly in sparse-reward and mixed-quality tasks. Furthermore, we show that TCR provides high-quality supervision for one-step flow-matching distillation, where the student can purify the teacher trajectory to achieve superior performance.
A \textbf{limitation} is that our current theory is based on simplifying assumptions and does not establish a general convergence guarantee.

\section*{Acknowledgments and Disclosures}

This work was supported by the Ningbo Global Innovation Center, Zhejiang University (Grant No. 701G26003). The authors declare no competing interests.

\bibliographystyle{unsrtnat}
\bibliography{nips}

\appendix

\section{Method Details}
\subsection{Motivation}
\subsubsection{Why Denoising-Trajectory Instability Arises in Offline RL}
\label{app:oscillation}

We provide a theoretical perspective on why diffusion policies trained with standard objectives can exhibit \emph{denoising-trajectory instability} in offline reinforcement learning. The key issue is not whether intermediate denoising steps improve monotonically, but whether decoded action candidates remain support-consistent and value-reliable throughout the reverse diffusion process.

\paragraph{Independent optimization across denoising steps.}
Diffusion policies are typically trained by optimizing a denoising objective independently at each timestep:
\begin{equation}
\mathcal{L}_{\text{DP}}
= \mathbb{E}_{t,(s,a_0),\epsilon}
\left[
\left\|\epsilon - \epsilon_\theta(a_t,s,t)\right\|_2^2
\right].
\end{equation}
While this objective ensures that each conditional distribution
$p_\theta(a^{(t)} \mid s)$ matches the data distribution marginally, it does not impose any explicit constraint on the \emph{relationship between decoded predictions at different timesteps}. As a result, denoising steps are not jointly optimized to form a stable refinement trajectory, and decoded actions from neighboring steps may differ substantially in both local consistency and support with respect to the offline dataset.

\paragraph{Mismatch between likelihood optimization and offline value reliability.}
The diffusion objective is derived from likelihood or score matching, which encourages consistency with the data distribution rather than reliable value-aware action selection. In offline RL, this mismatch is particularly problematic because the usefulness of a generated action depends not only on whether it resembles the dataset, but also on whether it lies in a region where the critic can evaluate it reliably. Let $Q(a,s)$ denote an action-quality measure. Along the denoising trajectory, decoded action candidates may drift toward weakly supported regions of the action space, where value estimates become less reliable due to extrapolation error. Consequently, even when some intermediate predictions are locally good, subsequent denoising steps may move toward less reliable candidates, making final action selection sensitive to denoising dynamics. This phenomenon is especially pronounced on mixed-quality offline datasets, where high-return and low-return behaviors coexist.

\subsection{Q Function Learning.}%
In our framework, the Critic network is optimized by minimizing the Bellman error to evaluate the quality of the current policy. This process consists of the following three core components:
\paragraph{Target Value Computation.}To mitigate the distribution shift in offline datasets and the resulting value overestimation, we employ the Double Q-learning mechanism to construct the Temporal Difference (TD) target:$$y = r + \gamma \cdot \text{mask} \cdot \min_{j=1,2} Q_{\theta'_j}(s', a')$$Where:$y$ denotes the TD target value (Target Q).$r$ is the reward obtained from the environment or dataset at the current step.$\gamma$ is the discount factor, which is set to $0.99$ in our implementation.$\text{mask}$ is the terminal state mask ($1.0 - \text{terminated}$), used to truncate value propagation at the end of a task.$Q_{\theta'_j}$ represents the Target Critic networks, whose parameters $\theta'$ are maintained through a soft update mechanism to ensure target stability.$a'$ is the action for the next state.
\paragraph{Loss Function.}The Critic network updates its parameters $\theta$ by minimizing the Mean Squared Error (MSE) between the current Q-value prediction and the target value $y$:$$\mathcal{L}(\theta) = \mathbb{E}_{(s, a, r, s') \sim \mathcal{D}} \left[ \left( Q_\theta(s, a) - y \right)^2 \right]$$This loss function ensures that the predicted Q-values converge toward the current Bellman optimal estimate.\paragraph{Target Network Soft Update.}The target network parameters $\theta'$ do not undergo direct gradient descent updates. Instead, they track the parameters of the online network through Polyak averaging (soft update) to enhance training robustness:$$\theta' \leftarrow \tau \theta + (1 - \tau) \theta'$$In our implementation, the update rate $\tau$ is set to $0.005$. This slow parameter update method effectively smoothes the TD target and prevents oscillations during the training process.

\subsection{Additional Preliminary}
\paragraph{Markov Decision Process (MDP).} We formulate the agent-environment interaction as a finite-horizon Markov Decision Process (MDP), defined by the tuple $\mathcal{M} = (\mathcal{S}, \mathcal{A}, \mathcal{T}, \mathcal{R}, \mu_0, H)$. Here, $\mathcal{S}$ and $\mathcal{A}$ represent the continuous state and action spaces, respectively. The stochastic transition dynamics are governed by $\mathcal{T}: \mathcal{S} \times \mathcal{A} \to \Delta(\mathcal{S})$, where $\Delta(\mathcal{S})$ denotes the probability simplex over the state space. At each timestep $t$, the agent receives a scalar reward $r_t = \mathcal{R}(s_t, a_t)$, where $\mathcal{R}: \mathcal{S} \times \mathcal{A} \to \mathbb{R}$. The process initiates with a state $s_1$ sampled from the initial distribution $\mu_0$ and terminates after a fixed horizon $H$.

\subsection{Distillation to Single-Step Flow Matching}
To distill the TCR-enhanced diffusion policy into a one-step flow-matching policy, we follow a similar procedure as outlined in Section 3.4 of the main text. The key steps are as follows:
\begin{itemize}
    \item \textbf{Data Collection:} We first generate a dataset of state-action pairs by rolling out the TCR-enhanced diffusion policy in the environment. This dataset captures the behavior of the diffusion policy.
    \item \textbf{Flow-Matching Objective:} We then train a one-step flow-matching policy using the collected dataset. The flow-matching objective is defined as:
    \begin{equation}
    \mathcal{L}_{\text{FM}} = \mathbb{E}_{(s,a) \sim \mathcal{D}} \left[ \left\| a - f_\phi(s) \right\|_2^2 \right],
    \end{equation}
    where $f_\phi(s)$ is the one-step flow-matching policy parameterized by $\phi$.
    \item \textbf{Training:} We optimize the flow-matching objective using stochastic gradient descent, ensuring that the one-step policy learns to approximate the behavior of the TCR-enhanced diffusion policy.
\end{itemize}

\section{Theoretical Analysis of TCR as Support Regularization}
\label{app:theory}

In this section, we provide a theoretical perspective on why TCR improves the stability of diffusion policies in offline reinforcement learning. Our goal is not to prove strict monotonic improvement along denoising steps, but to show that, under suitable assumptions, TCR can be interpreted as a form of \emph{support regularization} that reduces off-support leakage and yields a tighter critic error bound on the behavior manifold.

\paragraph{Preliminaries and the restricted behavior manifold.}
Consider a discounted Markov Decision Process (MDP) $\mathcal{M}=(\mathcal{S},\mathcal{A},P,r,\gamma)$, where $\gamma\in(0,1)$. In offline reinforcement learning, the dataset $\mathcal{D}$ is collected by an unknown behavior policy $\pi_\beta$.

A central challenge in offline RL is that evaluating actions outside well-covered dataset regions can induce severe extrapolation error in Bellman backup. To focus the analysis on the behavior-supported region, we define the state-action behavior manifold as
\[
Z_\beta^* := \{(s,a)\mid s\in S_\beta^*,\ a\in \mathrm{supp}(\pi_\beta(\cdot\mid s))\},
\]
where
\[
S_\beta^* := \mathrm{supp}(d^{\pi_\beta}),
\]
and $d^{\pi_\beta}$ denotes the state visitation distribution induced by $\pi_\beta$.

For the restricted-manifold analysis below, we assume the following one-step transition closure property: for any $(s,a)\in Z_\beta^*$, the next state $s'\sim P(\cdot\mid s,a)$ satisfies $s'\in S_\beta^*$ almost surely. This is a technical assumption introduced to make the restricted-manifold Bellman analysis self-contained.

We define the restricted infinity norm over $Z_\beta^*$ as
\[
\|Q\|_{\infty,Z_\beta^*} := \sup_{(s,a)\in Z_\beta^*}|Q(s,a)|.
\]

We further define the support-constrained Bellman optimality operator
\[
(B_{\pi_\beta}^*Q)(s,a)
=
r(s,a)+\gamma\mathbb{E}_{s'\sim P(\cdot\mid s,a)}
\left[
\max_{a'\in \mathrm{supp}(\pi_\beta(\cdot\mid s'))}Q(s',a')
\right].
\]
Its fixed point is denoted by $Q_{\beta,\mathrm{supp}}^*$, which serves as the reference optimum under support-constrained policy improvement induced by the behavior-policy support. It should be interpreted as an in-support reference optimum rather than the globally optimal value function over the full action space.

\begin{lemma}[Contraction on the restricted state-action manifold]
The operator $B_{\pi_\beta}^*$ is a $\gamma$-contraction under the restricted norm $\|\cdot\|_{\infty,Z_\beta^*}$:
\[
\|B_{\pi_\beta}^*Q_1 - B_{\pi_\beta}^*Q_2\|_{\infty,Z_\beta^*}
\le
\gamma\|Q_1-Q_2\|_{\infty,Z_\beta^*}.
\]
\end{lemma}

\begin{proof}
For any $(s,a)\in Z_\beta^*$, the transition closure property ensures that $s'\sim P(\cdot\mid s,a)$ satisfies $s'\in S_\beta^*$ almost surely. For each such $s'$, the maximization is restricted to $a'\in \mathrm{supp}(\pi_\beta(\cdot\mid s'))$, so $(s',a')\in Z_\beta^*$. Therefore,
\[
\begin{aligned}
&|(B_{\pi_\beta}^*Q_1)(s,a)-(B_{\pi_\beta}^*Q_2)(s,a)| \\
&\le
\gamma \mathbb{E}_{s'\sim P(\cdot\mid s,a)}
\left[
\max_{a'\in \mathrm{supp}(\pi_\beta(\cdot\mid s'))}
|Q_1(s',a')-Q_2(s',a')|
\right] \\
&\le
\gamma \sup_{(s',a')\in Z_\beta^*}|Q_1(s',a')-Q_2(s',a')| \\
&=
\gamma\|Q_1-Q_2\|_{\infty,Z_\beta^*}.
\end{aligned}
\]
Taking the supremum over $(s,a)\in Z_\beta^*$ completes the proof.
\end{proof}

\paragraph{TCR as support regularization and the projected policy.}
In standard diffusion policies, intermediate denoising steps may drift away from the behavior-supported region due to stochastic reverse dynamics. In offline RL, evaluating such off-support actions can destabilize policy improvement and amplify Bellman backup error.

We interpret TCR as a form of support regularization: it biases denoising trajectories toward action candidates that remain closer to the underlying behavior manifold. To formalize this effect, we define the worst-case support deviation of a policy $\pi$ over the behavior state manifold as
\[
\Delta_{\infty,\beta}(\pi)
:=
\sup_{s\in S_\beta^*}
\mathrm{dist}\bigl(\pi(s),\mathrm{supp}(\pi_\beta(\cdot\mid s))\bigr),
\]
where $\mathrm{dist}(a,\mathcal{A}_0)$ denotes the shortest distance from an action $a$ to a set $\mathcal{A}_0$.

We assume that for every $s\in S_\beta^*$, the support set $\mathrm{supp}(\pi_\beta(\cdot\mid s))$ is nonempty and closed, so that the following nearest-point projection is well-defined. We define the projected policy by selecting any nearest in-support action:
\[
\tilde{\pi}_k(s)\in
\arg\min_{a\in \mathrm{supp}(\pi_\beta(\cdot\mid s))}
\mathrm{dist}\bigl(\pi_k^{\mathrm{TCR}}(s),a\bigr).
\]
Since $\mathrm{supp}(\pi_\beta(\cdot\mid s))$ is nonempty and closed, the minimum is attained, although the minimizer need not be unique. By construction, $\tilde{\pi}_k(s)\in \mathrm{supp}(\pi_\beta(\cdot\mid s))$, so the Bellman evaluation operator $B_{\tilde{\pi}_k}$ is closed on $Z_\beta^*$.

\begin{assumption}[Restricted support proximity induced by TCR]
Let $\pi_k^{\mathrm{TCR}}$ be the policy induced by TCR at iteration $k$. There exists a sequence $\{\delta_k\}_{k\ge 0}$ such that
\[
\Delta_{\infty,\beta}(\pi_k^{\mathrm{TCR}})\le \delta_k.
\]
\end{assumption}
\paragraph{Remark (Scope of the support-proximity assumption).}
Assumption B.2 characterizes a sufficient condition for controlling
critic error rather than a property guaranteed by TCR.
While TCR is designed to encourage trajectory consistency and
suppress unstable action candidates, it does not explicitly
enforce proximity to the behavior-policy support.
Therefore, the following analysis is conditional on this
assumption and does not establish a general support-proximity
guarantee for the proposed algorithm.
\begin{assumption}[Lipschitz critic and OOD leakage control]
For each $k$, the critic $Q_k(s,\cdot)$ is $L$-Lipschitz with respect to the action, i.e.,
\[
|Q_k(s,a_1)-Q_k(s,a_2)|
\le
L\,\mathrm{dist}(a_1,a_2),
\quad
\forall s\in S_\beta^*,\ \forall a_1,a_2\in\mathcal{A}.
\]
\end{assumption}

Under Assumption 1, the projection definition implies
\[
\mathrm{dist}\bigl(\pi_k^{\mathrm{TCR}}(s),\tilde{\pi}_k(s)\bigr)\le \delta_k,
\quad \forall s\in S_\beta^*.
\]
Therefore,
\[
\|B_{\pi_k^{\mathrm{TCR}}}Q_k - B_{\tilde{\pi}_k}Q_k\|_{\infty,Z_\beta^*}
\le
\gamma L\delta_k.
\]
Thus, the off-support leakage of $B_{\pi_k^{\mathrm{TCR}}}$ is controlled by its distance to a closed in-support operator.

\begin{assumption}[In-support optimization gap]
There exists a sequence $\{\eta_k\}_{k\ge 0}$ such that
\[
\|B_{\tilde{\pi}_k}Q_k - B_{\pi_\beta}^*Q_k\|_{\infty,Z_\beta^*}
\le
\gamma \eta_k.
\]
\end{assumption}

\begin{assumption}[Bounded critic approximation error]
The fitted critic update satisfies
\[
\|Q_{k+1}-B_{\pi_k^{\mathrm{TCR}}}Q_k\|_{\infty,Z_\beta^*}
\le
\epsilon_{\mathrm{approx}},
\]
where $\epsilon_{\mathrm{approx}}$ captures the approximation and statistical estimation error of the fitted critic when evaluated on the behavior manifold.
\end{assumption}

\begin{theorem}[Approximate critic error bound under TCR]
Under Lemma 1 and Assumptions 1--4, the critic sequence satisfies
\[
\|Q_{k+1}-Q_{\beta,\mathrm{supp}}^*\|_{\infty,Z_\beta^*}
\le
\epsilon_{\mathrm{approx}}
+\gamma(L\delta_k+\eta_k)
+\gamma\|Q_k-Q_{\beta,\mathrm{supp}}^*\|_{\infty,Z_\beta^*}.
\]
Consequently, if $\sup_k \delta_k\le \bar{\delta}$ and $\sup_k \eta_k\le \bar{\eta}$, then
\[
\limsup_{k\to\infty}
\|Q_k-Q_{\beta,\mathrm{supp}}^*\|_{\infty,Z_\beta^*}
\le
\frac{\epsilon_{\mathrm{approx}}+\gamma(L\bar{\delta}+\bar{\eta})}{1-\gamma}.
\]
In particular, if $\delta_k\to 0$ and $\eta_k\to 0$, then
\[
\limsup_{k\to\infty}
\|Q_k-Q_{\beta,\mathrm{supp}}^*\|_{\infty,Z_\beta^*}
\le
\frac{\epsilon_{\mathrm{approx}}}{1-\gamma}.
\]
\end{theorem}

\begin{proof}
By repeated application of the triangle inequality on the restricted norm,
\[
\begin{aligned}
&\|Q_{k+1}-Q_{\beta,\mathrm{supp}}^*\|_{\infty,Z_\beta^*} \\
&\le
\|Q_{k+1}-B_{\pi_k^{\mathrm{TCR}}}Q_k\|_{\infty,Z_\beta^*}
+
\|B_{\pi_k^{\mathrm{TCR}}}Q_k-B_{\tilde{\pi}_k}Q_k\|_{\infty,Z_\beta^*} \\
&\quad +
\|B_{\tilde{\pi}_k}Q_k-B_{\pi_\beta}^*Q_k\|_{\infty,Z_\beta^*}
+
\|B_{\pi_\beta}^*Q_k-B_{\pi_\beta}^*Q_{\beta,\mathrm{supp}}^*\|_{\infty,Z_\beta^*}.
\end{aligned}
\]
The first term is bounded by $\epsilon_{\mathrm{approx}}$ from Assumption 4. The second term is bounded by $\gamma L\delta_k$ from Assumptions 1--2. The third term is bounded by $\gamma\eta_k$ from Assumption 3. The fourth term is bounded by
\[
\gamma\|Q_k-Q_{\beta,\mathrm{supp}}^*\|_{\infty,Z_\beta^*}
\]
by Lemma 1. Combining the four bounds yields
\[
\|Q_{k+1}-Q_{\beta,\mathrm{supp}}^*\|_{\infty,Z_\beta^*}
\le
\epsilon_{\mathrm{approx}}
+\gamma L\delta_k
+\gamma\eta_k
+\gamma\|Q_k-Q_{\beta,\mathrm{supp}}^*\|_{\infty,Z_\beta^*}.
\]

Unrolling the recursion gives
\[
\|Q_k-Q_{\beta,\mathrm{supp}}^*\|_{\infty,Z_\beta^*}
\le
\gamma^k\|Q_0-Q_{\beta,\mathrm{supp}}^*\|_{\infty,Z_\beta^*}
+
\sum_{i=0}^{k-1}\gamma^{k-1-i}
\bigl(\epsilon_{\mathrm{approx}}+\gamma(L\delta_i+\eta_i)\bigr).
\]
If $\delta_i\le \bar{\delta}$ and $\eta_i\le \bar{\eta}$, then taking the limit supremum as $k\to\infty$ yields
\[
\limsup_{k\to\infty}
\|Q_k-Q_{\beta,\mathrm{supp}}^*\|_{\infty,Z_\beta^*}
\le
\frac{\epsilon_{\mathrm{approx}}+\gamma(L\bar{\delta}+\bar{\eta})}{1-\gamma}.
\]
If $\delta_k\to 0$ and $\eta_k\to 0$, the residual extrapolation and optimization gaps vanish asymptotically, yielding
\[
\limsup_{k\to\infty}
\|Q_k-Q_{\beta,\mathrm{supp}}^*\|_{\infty,Z_\beta^*}
\le
\frac{\epsilon_{\mathrm{approx}}}{1-\gamma}.
\]
\end{proof}

\paragraph{Discussion and limitations.}
Theorem B.6 provides a sufficient-condition analysis of critic
error rather than a convergence guarantee for TCR.
Specifically, the bound holds under support proximity,
Lipschitz continuity of the critic, transition closure on the
behavior-supported manifold, and bounded approximation and
optimization errors.
These assumptions facilitate the analysis but may be difficult
to verify in practical offline RL settings.
Importantly, our analysis does not establish that TCR
necessarily satisfies the support-proximity condition.
Instead, it characterizes how critic error can be controlled
when the learned policy remains sufficiently close to the
behavior support.
TCR encourages trajectory consistency through training-time
rectification and inference-time voting, while our empirical
analyses of action deviation and Q-value fluctuation provide
supporting evidence of improved stability.
These observations are consistent with the theoretical
motivation but do not constitute a formal verification
of the assumptions.

\section{Experiment Details}
\subsection{Experimental Environments and Datasets}
\label{app:experiments_dataset}
We evaluate our method on an extensive set of benchmarks spanning five distinct domains within the D4RL suite (Gym-MuJoCo, Adroit, Kitchen, Maze2D, and AntMaze), complemented by the challenging OGBench datasets and complex robotic manipulation scenarios. This diverse selection allows us to investigate performance across varying degrees of data quality, trajectory sub-optimality, and task complexity. Consequently, our experiments provide a holistic view of the agent's ability to learn effective policies in both dense and sparse reward settings.
\paragraph{Gym-MuJoCo}
Gym-MuJoCo locomotion tasks serve as standard benchmarks for continuous control. These tasks, such as HalfCheetah, Hopper, and Walker2d, are characterized by smooth reward functions and dense feedback signals. The datasets include trajectories generated by policies of varying quality: random, medium, expert, and medium-expert, representing different levels of optimality. While expert and medium-expert provide high-quality trajectories, medium, random, and medium-replay contain suboptimal and exploratory behavior, offering diverse state-action coverage for offline learning.

\paragraph{Adroit}
Adroit tasks involve the precise manipulation of a high-dimensional, 24-DoF robotic hand for tasks such as Pen (twirling), Hammer (hitting a nail), Door (opening a handle), and Relocate (moving an object). Unlike locomotion, these tasks feature extremely complex action spaces and highly sparse reward signals. The datasets typically consist of a small number of human demonstrations or trajectories generated by behavioral cloning. The primary challenge lies in learning complex coordination and fine motor skills from extremely narrow and non-structured data distributions.

\paragraph{Maze2D}
Maze2D is a navigation benchmark that requires an agent to reach a target location within 2D layouts of varying complexity, such as U-maze, Medium, and Large mazes. The datasets primarily consist of non-goal-directed, random-walk trajectories that do not contain complete demonstrations from start to finish. This makes Maze2D an ideal platform for evaluating the "stitching" capability of offline algorithms---testing whether they can extract and re-compose fragmented, suboptimal experiences into a single, globally optimal path.

\paragraph{AntMaze}
AntMaze combines the complex dynamics of an 8-DoF quadruped (Ant) with challenging maze navigation. Compared to Maze2D, the Ant agent introduces higher dimensionality and the risk of flipping over, making the physics much more difficult to manage. The datasets typically feature expert-generated trajectories for various start and goal pairs, representing a quintessential long-horizon, sparse-reward task. Algorithms must not only demonstrate strong stitching capabilities but also handle significant distribution shifts in high-dimensional non-linear systems.

\paragraph{OGBench}
The Offline Generalization Benchmark (OGBench) is a novel suite designed to evaluate large-scale generalization across a diverse set of tasks, categorized as follows:
\begin{itemize}
    \item \textbf{AntMaze (Large/Giant):} These tasks require an Ant agent to navigate massive maze environments with extremely long-horizon goals. The datasets contain disjointed exploratory paths, testing the limits of trajectory stitching under high-dimensional dynamics.
    \item \textbf{HumanoidMaze (Medium/Large):} This task elevates navigation difficulty by introducing a humanoid agent. It serves as a critical test for handling high-dimensional non-linear systems and severe distribution shifts where the agent must maintain balance while planning.
    \item \textbf{Cube (Single/Double):} These tasks focus on object manipulation, ranging from basic grasping of a single cube to complex inter-object interactions like stacking two cubes. They evaluate fine-grained tactile control and coordination within continuous action spaces.
    \item \textbf{Scene (Single):} This task places manipulation within complex visual backgrounds with various distractors, emphasizing the ability to extract key features from high-dimensional visual inputs and maintain spatial generalization.
    \item \textbf{Puzzle (3x3/4x4):} These are high-dimensional logical reasoning tasks requiring the agent to restore a slider puzzle. With exponential state-space growth and strict logical dependencies, they challenge the algorithm's ability to solve combinatorial optimization problems.
\end{itemize}

\paragraph{Robotic Manipulation Tasks}
These tasks focus on fine-grained manipulation and contact-rich interactions using various robotic platforms (e.g., Panda or Sawyer arms):
\begin{itemize}
    \item \textbf{Blockpushing/PushT:} These tasks require the agent to push objects (blocks or T-shaped structures) to target poses. They emphasize the learning of multimodal action distributions and precise spatial coordination.
    \item \textbf{Lift / Can / Square (MH):} These environments, often sourced from the Robomimic benchmark, involve picking up a cube, placing a can into a bin, or fitting a square nut onto a peg. The ``MH'' (Multi-Human) datasets are particularly challenging as they contain diverse, non-optimal demonstrations from multiple operators with varying skill levels.
    \item \textbf{Tool Hang (PH):} This task requires an agent to use a tool to hang an object on a frame, involving complex kinematic chains and precise insertion. The ``PH'' (Proficient Human) data provides high-quality but narrow demonstrations that test an algorithm's ability to stay within the supported state-action distribution.
    \item \textbf{Transport:} A multi-stage task where two robotic arms must coordinate to move an object from one bin to another. This environment evaluates the ability of offline RL algorithms to handle long-horizon temporal dependencies and inter-agent (or dual-arm) coordination.
\end{itemize}

\subsection{Implementation Details}
\subsubsection{Hardware \& Hyper-parameters}
All the experiments were conducted on a server with 8 NVIDIA
\textsuperscript{\textregistered}  A800 GPUs. The diffusion policy and one-step flow-matching policy were implemented using JAX and Flax. We used the Adam optimizer with a learning rate of 3e-4 for training both diffusion policies and one-step policies. 
The batch size was set to 256 for all experiments. 
The training process for diffusion policies typically took around 4 hours, while distilling into one-step policies took approximately 1 hour. Related Hyperparameters are listed in Table~\ref{tab:tcr_hyperparams}.

\begin{table}[h]
    \centering
    \caption{Key hyperparameter of our algorithm.}
    \label{tab:tcr_hyperparams}
    \begin{tabular}{ll}
        \toprule
        \textbf{Hyperparameter} & \textbf{Value} \\
        \midrule
        Learning rate & 0.0003 \\
        Gradient steps & 1000000 \\
        Minibatch size & 256 \\
        Actor hidden dims & [512, 512, 512, 512] \\
        Value hidden dims & [512, 512, 512, 512] \\
        Target network smoothing coefficient $\tau$ & 0.005 \\
        Discount factor $\gamma$ & 0.99 \\
        Diffusion steps & 100 \\
        Q aggregation strategy & min \\
        Voting alpha & 10 \\
        \bottomrule
    \end{tabular}
\end{table}

\subsubsection{Compared Approaches}
For diffusion-policy baselines, we use the standard diffusion-policy training described in Section~3.1 without TCR. For one-step flow-matching baselines, we follow the distillation procedure in Section~\ref{sec:distill} using standard diffusion policies as teachers. All baselines are reproduced under the same experimental settings with their official implementations whenever available for fair comparison.  

\subsubsection{Metrics}
For D4RL, we report the normalized score:
\begin{equation*}
\text{Normalized\_Score} =
\frac{\text{Return}_{\text{current}} - \text{Return}_{\text{random}}}
{\text{Return}_{\text{expert}} - \text{Return}_{\text{random}}}
\times 100.
\end{equation*}
A normalized score of $100$ indicates expert-level performance, while a score of $0$ corresponds to random behavior. For OGBench, we follow the standard benchmark protocol and report the corresponding task performance scores.

\section{Additional Results}
\label{app:add_res}
\subsection{Additional Analysis}

\subsubsection{Training Dynamics Analysis}
\label{app:learning_curve}

\begin{figure*}[t]

    \centering

    \includegraphics[width=\textwidth]{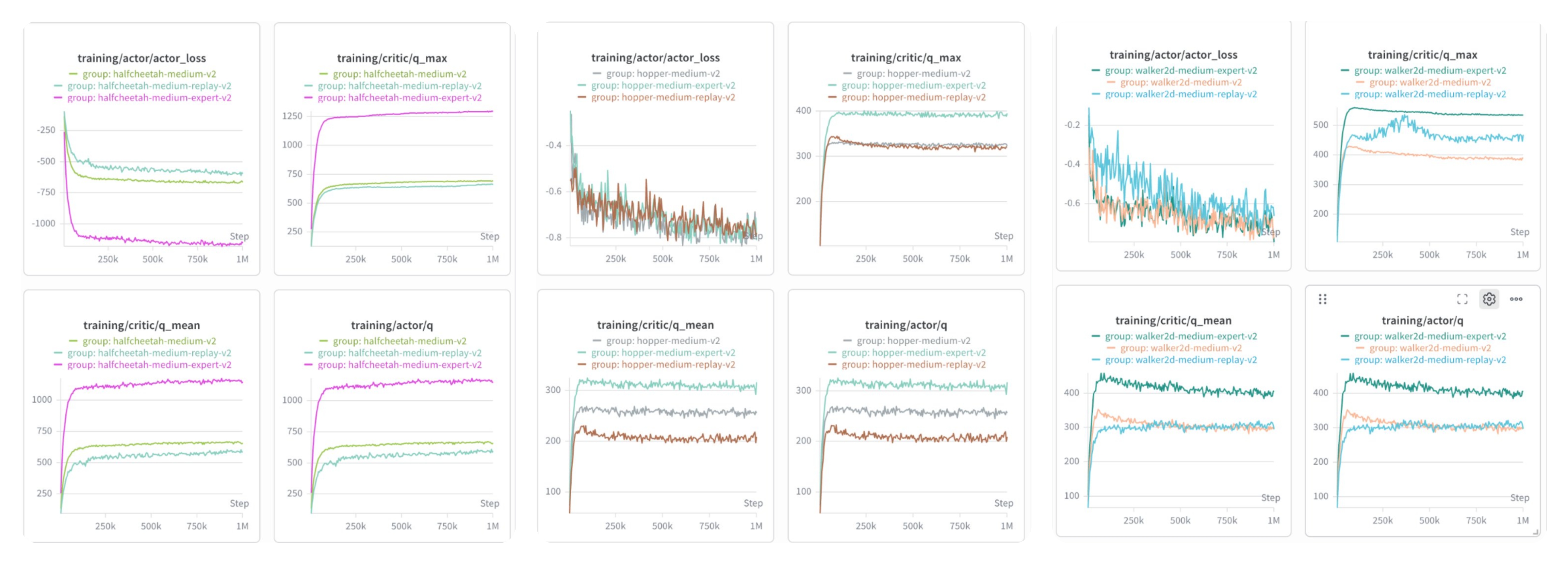}

    \caption{Training dynamics of TCR on representative Gym locomotion tasks. We report actor loss, critic statistics, and actor-side Q-values under different dataset qualities. The curves show stable optimization behavior across medium, medium-replay, and medium-expert settings.}

    \label{fig:training_dynamics}

\end{figure*}

We provide additional training curves in Fig.~\ref{fig:training_dynamics} to examine the optimization behavior of TCR. The curves show that TCR remains numerically stable throughout training and does not introduce noticeable optimization instability. In particular, the actor loss decreases smoothly without divergence, while \texttt{critic/q\_mean} and \texttt{actor/q} remain closely aligned and quickly enter stable regimes. This suggests that TCR does not destabilize critic learning; instead, it helps maintain a coherent value signal between actor and critic during optimization. Overall, these training dynamics are consistent with our interpretation that TCR improves denoising-trajectory stability without sacrificing optimization stability.

\subsubsection{Efficiency Analysis}
\label{app:efficiency}

We further report the inference efficiency of TCR and its distilled one-step student in Table~\ref{tab:efficiency}. We compare standard Diffusion Policy (DP), DP enhanced with TCR, and the final distilled student under a batch size of 256. For DP-based methods, we use 100 reverse diffusion steps, while the student generates actions in a single step.

\begin{table}[t]
\centering
\small
\caption{Inference efficiency comparison between standard Diffusion Policy (DP), DP enhanced with TCR, and the distilled one-step student.}
\label{tab:efficiency}
\begin{tabular}{lccccc}
\toprule
Method & Steps & Batch Time (ms) & Sample Time (ms) & Throughput (samples/s) & Relative Speed \\
\midrule
DP      & 100 & 8.467 & 0.0331 & 30234.9   & 1.00$\times$ \\
DP+TCR  & 100 & 8.665 & 0.0338 & 29549.9   & 0.98$\times$ \\
Student & 1   & 0.208 & 0.0008 & 1230769.2 & 40.72$\times$ \\
\bottomrule
\end{tabular}
\end{table}

The results show that the voting mechanism in TCR introduces only a marginal inference overhead on the multi-step diffusion teacher: the batch inference time changes from $8.467$ ms for DP to $8.665$ ms for DP+TCR, corresponding to only about $2.3\%$ additional overhead. In contrast, the distilled one-step student requires only $0.208$ ms per batch, achieving about $40.72\times$ speedup over the original diffusion policy. These results indicate that TCR improves policy quality with negligible additional cost on the teacher side, while the distilled student provides a substantial efficiency gain for deployment.

\subsubsection{Additional Value Trend Analysis}
\label{app:qvalue_trend}

\begin{figure}[ht!]
    \centering
    \includegraphics[width=0.72\linewidth]{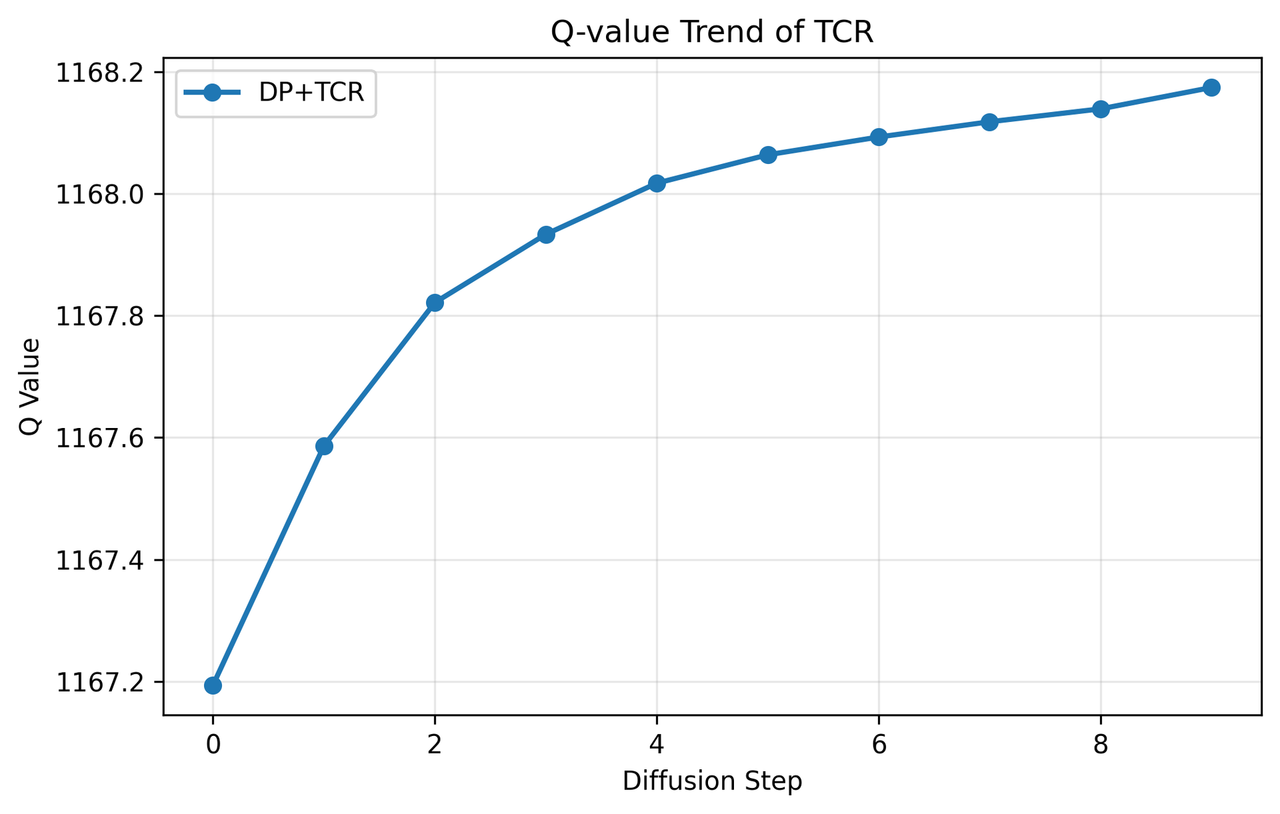}
    \caption{Q-value trend of TCR across diffusion steps. The critic value under TCR remains stable and gradually improves across the denoising process, suggesting that TCR reduces late-stage degradation and supports more reliable value-guided action selection.}
    \label{fig:tcr_qvalue_trend}
\end{figure}

We further visualize the Q-value trend of TCR across diffusion steps in Figure~\ref{fig:tcr_qvalue_trend}. The critic value remains stable and gradually improves during denoising, suggesting that TCR reduces late-stage degradation in decoded action quality. We emphasize that this result is intended as an empirical observation rather than a guarantee of strict monotonic improvement.

\paragraph{Effectiveness of Consistency Components.}
The results demonstrate that both Consistency Voting and Action Consistency Rectification are essential for stabilizing policy performance.
\begin{itemize}
    \item \textbf{Individual Contributions:} Incorporating either CV or CR alone yields improvements over the standard DP baseline. For instance, the average normalized score increases from 50.8 (DP) to 53.0 (DP+CV) and 52.5 (DP+CR). This confirms that mitigating policy oscillation—whether through inference-time voting or training-time rectification—benefits action quality.
    \item \textbf{Synergistic Effect:} The combination of both components (DP+TCR) results in a further performance boost, raising the average score to 55.9. This indicates that enforcing trajectory coherence during training (ACR) and refining outputs during inference (Voting) are complementary, leading to a stronger teacher policy.
\end{itemize}

\paragraph{Distillation as Policy Refinement (Student $>$ Teacher).}
A remarkable finding in our experiments is that the final distilled one-step policy (\textbf{Ours}) significantly outperforms its teacher (\textbf{DP+TCR}), achieving the highest average score of 60.4.
\begin{itemize}
    \item This phenomenon is particularly pronounced in the \textbf{Hammer-cloned} task, where the student policy achieves a score of 15.12, compared to the teacher's 2.99.
    \item This validates the core design of our distillation pipeline: the \textbf{Trajectory Consistency Voting} mechanism successfully acts as a data curator. By utilizing the learned critic $Q_\Phi$ to selectively filter out oscillatory or low-quality trajectories from the teacher and aggregating only the stable, high-value actions as targets, the student policy effectively ``cleans'' the behavior distribution. This results in a self-improvement effect where the distilled policy transcends the performance limitations of the teacher.
\end{itemize}

\paragraph{Robustness on Suboptimal Data.}
Our method demonstrates superior robustness on the challenging \textit{Human} and \textit{Cloned} datasets, which are characterized by high noise and multimodality.
\begin{itemize}
    \item In the \textbf{Pen-human} task, our method achieves a state-of-the-art score of 101.88, drastically surpassing the strongest baseline (IDQL: 76.0) and the standard DP (77.95).
    \item These results suggest that TCR is uniquely capable of stabilizing learning in scenarios where data quality is inconsistent, making it a highly effective solution for offline RL with imperfect demonstrations.
\end{itemize}

\subsection{Additional Quantitative Results}
We provide the complete experimental results on Maze2D benchmarks in Table~\ref{tab:d4rl_results_sota_filtered_headers_full} and AntMaze benchmarks in Table~\ref{tab:antmaze_gen_results_6tasks}. Our method consistently outperforms existing baselines across all tasks, demonstrating its effectiveness in stabilizing diffusion policies and enhancing action quality. 
Furthermore, results on the full OGBench suite, as shown in Table~\ref{tab7:ogbench_full},
highlight our method's versatility. By achieving superior results in both state-based and pixel-based domains, our approach underscores its scalability and effectiveness for high-dimensional, goal-conditioned offline RL.

\subsection{Statistic Significance}
We also provide the performance of the one-step distilled version of our method on Gym Locomotion, Adroit, and AntMaze tasks in Tables~\ref{tab:distilled_gym_appendix}, \ref{tab:distilled_adroit_appendix}, and \ref{tab:distilled_antmaze_appendix}, respectively. The results are reported as mean $\pm$ standard deviation across multiple runs, demonstrating the statistical significance of our method's performance improvements over baselines. The consistent performance gains across different seeds and tasks further validate the robustness and reliability of our approach in various offline RL settings.

\begin{table}[t]
\centering
\small
\caption{Performance of the one-step distilled version (\textit{Ours}) on Gym Locomotion tasks. Results are reported as mean $\pm$ standard deviation.}
\label{tab:distilled_gym_appendix}
\begin{tabular}{lccc}
\toprule
Dataset & HalfCheetah & Hopper & Walker2d \\
\midrule
Medium-Expert & $110.1 \pm 1.1$ & $113.4 \pm 0.7$ & $114.0 \pm 1.2$ \\
Medium        & $61.0 \pm 0.5$  & $103.3 \pm 0.6$ & $90.0 \pm 0.2$ \\
Medium-Replay & $52.7 \pm 1.3$  & $103.3 \pm 2.6$ & $100.7 \pm 2.2$ \\
\bottomrule
\end{tabular}
\end{table}

\begin{table}[t]
\centering
\small
\caption{Performance of the one-step distilled version (\textit{Ours}) on Adroit tasks. Results are reported as mean $\pm$ standard deviation.}
\label{tab:distilled_adroit_appendix}
\begin{tabular}{lcc}
\toprule
Dataset & Pen-cloned & Hammer-cloned \\
\midrule
Cloned & $94.0 \pm 1.0$ & $15.1 \pm 1.5$ \\
\bottomrule
\end{tabular}
\end{table}

\subsection{Results on hyper-parameter sensitivity}
\label{app:hyper}

To examine the robustness of TCR with respect to hyper-parameter choices, we conduct a small ablation on the temperature parameter $\alpha$ and the local window size $k$ used in trajectory consistency voting. Table~\ref{tab:hyper_ablation} reports the results under different combinations of $\alpha$ and $k$.

\begin{table}[t]
\centering
\small
\caption{Hyper-parameter sensitivity of TCR under different temperature $\alpha$ and window size $k$.}
\label{tab:hyper_ablation}
\begin{tabular}{lcccc}
\toprule
\multirow{2}{*}{Window size $k$} & \multicolumn{4}{c}{Temperature $\alpha$} \\
\cmidrule(lr){2-5}
 & 0 & 1 & 5 & 10 \\
\midrule
1 & 108.63866 & 109.13496 & 108.19550 & 109.34100 \\
3 & 109.06708 & 108.37460 & 108.14693 & 107.96318 \\
5 & 109.95129 & 108.87620 & 108.99180 & 110.17854 \\
7 & 110.37451 & 109.30017 & 108.76131 & 107.94976 \\
\bottomrule
\end{tabular}
\end{table}

The results show that TCR does not rely on a brittle hand-tuned parameter combination, but remains stable under moderate changes of both $\alpha$ and $k$. Across all tested settings, the performance variation is relatively small, suggesting that the proposed trajectory consistency voting mechanism is robust to reasonable hyper-parameter choices.

For the kernel bandwidth $\gamma$, we do not treat it as a heavily hand-tuned free hyper-parameter. Instead, we adopt a standard data-adaptive heuristic from kernel methods:
\begin{equation}
\gamma^2 = \mathrm{median}\!\left(\left\|\hat{a}_0^{(t)} - \hat{a}_0^{(j)}\right\|_2^2\right),
\end{equation}
where the median is computed over action pairs within the current local trajectory window. In this way, the bandwidth is automatically matched to the intrinsic scale of decoded actions, rather than requiring extensive manual tuning.

\subsection{Final-Step Action Quality and Critic Guidance}
\label{app:final_step}

In offline RL, the quality of the final decoded action is particularly important, since value-guided action selection depends on the critic estimate of the generated action. If the policy produces weakly supported or out-of-distribution action candidates, critic estimation can become less reliable due to extrapolation error, which in turn degrades final action selection. To further examine this effect, we compare standard Diffusion Policy (DP), its critic-guided variant (denoted as DQL), and our method on representative Gym tasks.

Table~\ref{tab:dp_dql_ours} shows that adding critic guidance already improves over standard DP, while TCR further improves over both baselines. This result supports our motivation that, in critic-guided offline RL, stabilizing denoising trajectories and improving the reliability of the final decoded action are both important for strong policy performance.

\begin{table}[t]
\centering
\caption{Comparison between standard Diffusion Policy (DP), critic-guided Diffusion Q-Learning (DQL), and our method on Gym tasks. Results of \textit{Ours} are reported as mean $\pm$ standard deviation.}
\label{tab:dp_dql_ours}
\begin{tabular}{lccc}
\toprule
Gym Task & DP & DQL & Ours \\
\midrule
halfcheetah-medium-v2   & 42.5  & 51.1  & $61.0 \pm 0.5$ \\
hopper-medium-v2        & 57.5  & 90.5  & $103.3 \pm 0.6$ \\
walker2d-medium-v2      & 71.1  & 87.0  & $90.0 \pm 0.2$ \\
\midrule
halfcheetah-medium-replay-v2 & 38.9  & 47.8  & $52.7 \pm 1.3$ \\
hopper-medium-replay-v2      & 35.9  & 101.3 & $103.3 \pm 2.6$ \\
walker2d-medium-replay-v2    & 46.6  & 95.5  & $100.7 \pm 2.2$ \\
\midrule
halfcheetah-medium-expert-v2 & 73.2  & 96.8  & $110.1 \pm 1.1$ \\
hopper-medium-expert-v2      & 92.7  & 111.1 & $113.4 \pm 0.7$ \\
walker2d-medium-expert-v2    & 108.5 & 110.1 & $114.0 \pm 1.2$ \\
\bottomrule
\end{tabular}
\end{table}

\begin{table}[!htbp]
\centering
\small
\caption{Performance of the one-step distilled version (\textit{Ours}) on AntMaze tasks. Results are reported as mean $\pm$ standard deviation.}
\label{tab:distilled_antmaze_appendix}
\begin{tabular}{lcccc}
\toprule
Dataset & AntMaze-U & AntMaze-U-D & AntMaze-M-D & AntMaze-L-D \\
\midrule
MazeResults & $100.0 \pm 2.0$ & $98.0 \pm 6.0$ & $86.0 \pm 4.0$ & $94.0 \pm 6.0$ \\
\bottomrule
\end{tabular}
\end{table}

\begin{table*}[!htbp]
    \centering
    \caption{\textbf{Normalized scores on Maze2D benchmarks.}
    }
    \label{tab:d4rl_results_sota_filtered_headers_full}

    \begingroup
    \small
    \setlength{\tabcolsep}{3pt}
    \renewcommand{\arraystretch}{1.1}

    \begin{tabular}{@{}lcccccccccccc@{}}
        \toprule
        \textbf{Task}
        & \textbf{CQL}
        & \textbf{IQL}
        & \textbf{TD3+BC}
        & \textbf{DT}
        & \textbf{GDT}
        & \textbf{QT}
        & \textbf{DD}
        & \textbf{IDQL}
        & \textbf{Diffuser}
        & \textbf{FQL}
        & \textbf{DP}
        & \textbf{Ours} \\
        \midrule

        Maze2D-U
        & 94.7 & 42.1 & 14.8 & 31.0 & 50.4
        & 57.3 & 113.9 & 42.3 & 113.9
        & 83.1 & 10.7 & \textbf{160.6} \\

        Maze2D-Med
        & 41.8 & 34.9 & 62.1 & 8.2 & 7.8
        & 13.3 & 121.5 & -2.1 & 121.5
        & 107.1 & 15.9 & \textbf{122.1} \\

        Maze2D-Large
        & 49.6 & 61.7 & 88.6 & 2.3 & 0.7
        & 31.0 & 123.0 & 31.8 & 123.0
        & 160.0 & 13.0 & \textbf{219.1} \\

        \midrule

        \rowcolor{lm_purple_low}
        \textbf{Average}
        & 62.0 & 46.2 & 55.2 & 13.8 & 19.6
        & 33.9 & 119.5 & 24.0 & 119.5
        & 116.7 & 13.2 & \textbf{167.3} \\

        \bottomrule
    \end{tabular}

    \endgroup
\end{table*}

\begin{table}[!htbp]
    \centering
    \caption{\textbf{Normalized scores on AntMaze benchmarks.} }
    \label{tab:antmaze_gen_results_6tasks}
    
        \begin{tabular}{lccccc} 
            \toprule
            & \multicolumn{5}{c}{\textbf{Generative Policies}} \\
            \cmidrule(lr){2-6} 
            \textbf{Task} & \textbf{IDQL} & \textbf{SRPO} & \textbf{FQL} & \textbf{DP} & \textbf{Ours} \\
            \midrule
            AntMaze-U     & 93.8 & 97.1 & 96.0 & 62.0 & \textbf{100.0} \\
            AntMaze-U-D   & 62.0 & 82.1 & 89.0 & 62.0 & \textbf{98.0} \\
            AntMaze-M-P   & 86.6 & 80.7 & 78.0 & 0.0 & {86.0} \\
            AntMaze-M-D   & 83.5 & 75.0 & 71.0 & 0.0 & \textbf{86.0} \\
            AntMaze-L-P   & 57.0 & 53.6 & 84.0 & 0.0 & {72.0} \\
            AntMaze-L-D   & 56.4 & 53.6 & 83.0 & 0.0 & \textbf{94.0} \\
            \midrule
            \rowcolor{lm_purple_low}\textbf{Average} & 73.2 & 73.7 & 83.5 & 20.7 & \textbf{89.3} \\
            \bottomrule
        \end{tabular}
    
\end{table}

\begin{table*}[t]
\centering
\caption{\textbf{Full OGBench Experimental Results.}
The left panel presents navigation environments, while the right
panel presents manipulation environments.
We compare our method against diffusion-based baselines.
\textbf{Bold} indicates the highest score for each task,
and $(*)$ denotes the primary evaluation task.}
\label{tab7:ogbench_full}

\begingroup
\small
\setlength{\tabcolsep}{2pt}
\renewcommand{\arraystretch}{1.0}

\begin{minipage}[t]{0.49\textwidth}
\centering
\begin{tabular}{@{}lcccc@{}}
\toprule
& \multicolumn{3}{c}{\textbf{Diffusion Baselines}}
& \textbf{Proposed} \\
\cmidrule(lr){2-4}
\cmidrule(lr){5-5}
\textbf{Navigation Task} & IDQL & SRPO & CAC & \textbf{Ours} \\
\midrule

\multicolumn{5}{l}{\textit{\textbf{AntMaze Large Navigate}}} \\
Task 1 $(*)$ & 0 & 0 & 42 & \textbf{96} \\
Task 2 & \textbf{14} & 4 & 1 & 2 \\
Task 3 & 26 & 3 & 49 & \textbf{98} \\
Task 4 & 62 & 45 & 17 & \textbf{94} \\
Task 5 & 2 & 1 & 55 & \textbf{96} \\
\midrule

\multicolumn{5}{l}{\textit{\textbf{AntMaze Giant Navigate}}} \\
Task 1 $(*)$ & 0 & 0 & 0 & \textbf{12} \\
Task 2 & 0 & 0 & 0 & \textbf{2} \\
Task 3 & 0 & 0 & 0 & 0 \\
Task 4 & 0 & 0 & 0 & \textbf{2} \\
Task 5 & 0 & 0 & 0 & \textbf{48} \\
\midrule

\multicolumn{5}{l}{\textit{\textbf{HumanoidMaze Medium Navigate}}} \\
Task 1 $(*)$ & 1 & 0 & \textbf{38} & 34 \\
Task 2 & 1 & 1 & 47 & \textbf{52} \\
Task 3 & 0 & 2 & \textbf{83} & 12 \\
Task 4 & 1 & 1 & \textbf{5} & 3 \\
Task 5 & 1 & 3 & \textbf{91} & 64 \\
\midrule

\multicolumn{5}{l}{\textit{\textbf{HumanoidMaze Large Navigate}}} \\
Task 1 $(*)$ & 0 & 0 & 1 & \textbf{2} \\
Task 2 & 0 & 0 & 0 & 0 \\
Task 3 & \textbf{3} & 1 & 2 & 2 \\
Task 4 & 0 & 0 & 0 & 0 \\
Task 5 & 0 & 0 & 0 & 0 \\
\midrule

\multicolumn{5}{l}{\textit{\textbf{AntSoccer Arena Navigate}}} \\
Task 1 & \textbf{44} & 2 & 1 & 12 \\
Task 2 & \textbf{15} & 3 & 0 & 4 \\
Task 3 & 0 & 0 & \textbf{8} & 6 \\
Task 4 $(*)$ & 0 & 0 & 0 & \textbf{2} \\
Task 5 & 0 & 0 & 0 & \textbf{4} \\
\midrule

\rowcolor{lm_purple_low}
\textbf{Average} & 6.80 & 2.64 & 17.60 & \textbf{25.88} \\
\bottomrule
\end{tabular}
\end{minipage}
\hfill
\begin{minipage}[t]{0.49\textwidth}
\centering
\begin{tabular}{@{}lcccc@{}}
\toprule
& \multicolumn{3}{c}{\textbf{Diffusion Baselines}}
& \textbf{Proposed} \\
\cmidrule(lr){2-4}
\cmidrule(lr){5-5}
\textbf{Manipulation Task} & IDQL & SRPO & CAC & \textbf{Ours} \\
\midrule

\multicolumn{5}{l}{\textit{\textbf{Cube Single Play}}} \\
Task 1 & 95 & 89 & 77 & \textbf{98} \\
Task 2 $(*)$ & 96 & 82 & 80 & \textbf{99} \\
Task 3 & \textbf{99} & 96 & 98 & \textbf{99} \\
Task 4 & 93 & 70 & 91 & \textbf{98} \\
Task 5 & 90 & 61 & 80 & \textbf{96} \\
\midrule

\multicolumn{5}{l}{\textit{\textbf{Cube Double Play}}} \\
Task 1 & \textbf{39} & 7 & 21 & 36 \\
Task 2 $(*)$ & \textbf{16} & 2 & 2 & 10 \\
Task 3 & \textbf{17} & 0 & 3 & 4 \\
Task 4 & 0 & 0 & 0 & 0 \\
Task 5 & 1 & 0 & 3 & \textbf{4} \\
\midrule

\multicolumn{5}{l}{\textit{\textbf{Scene Play}}} \\
Task 1 & \textbf{100} & 94 & \textbf{100} & \textbf{100} \\
Task 2 $(*)$ & 33 & 2 & 50 & \textbf{88} \\
Task 3 & 94 & 4 & 49 & \textbf{100} \\
Task 4 & 4 & 0 & 0 & \textbf{6} \\
Task 5 & 0 & 0 & 0 & 0 \\
\midrule

\multicolumn{5}{l}{\textit{\textbf{Puzzle 3x3 Play}}} \\
Task 1 & 52 & 89 & 97 & \textbf{98} \\
Task 2 & 0 & 0 & 0 & \textbf{86} \\
Task 3 & 0 & 0 & 0 & \textbf{28} \\
Task 4 $(*)$ & 0 & 0 & 0 & \textbf{36} \\
Task 5 & 0 & 0 & 0 & \textbf{76} \\
\midrule

\multicolumn{5}{l}{\textit{\textbf{Puzzle 4x4 Play}}} \\
Task 1 & 48 & 24 & 44 & \textbf{64} \\
Task 2 & \textbf{14} & 0 & 0 & 6 \\
Task 3 & \textbf{34} & 21 & 29 & 24 \\
Task 4 $(*)$ & 26 & 7 & 1 & \textbf{40} \\
Task 5 & \textbf{24} & 1 & 0 & 4 \\
\midrule

\rowcolor{lm_purple_low}
\textbf{Average} & 39.00 & 25.96 & 33.00 & \textbf{52.00} \\
\bottomrule
\end{tabular}
\end{minipage}

\endgroup
\end{table*}

\begin{figure}[!htbp]
    \centering
    \includegraphics[width=0.9\textwidth]{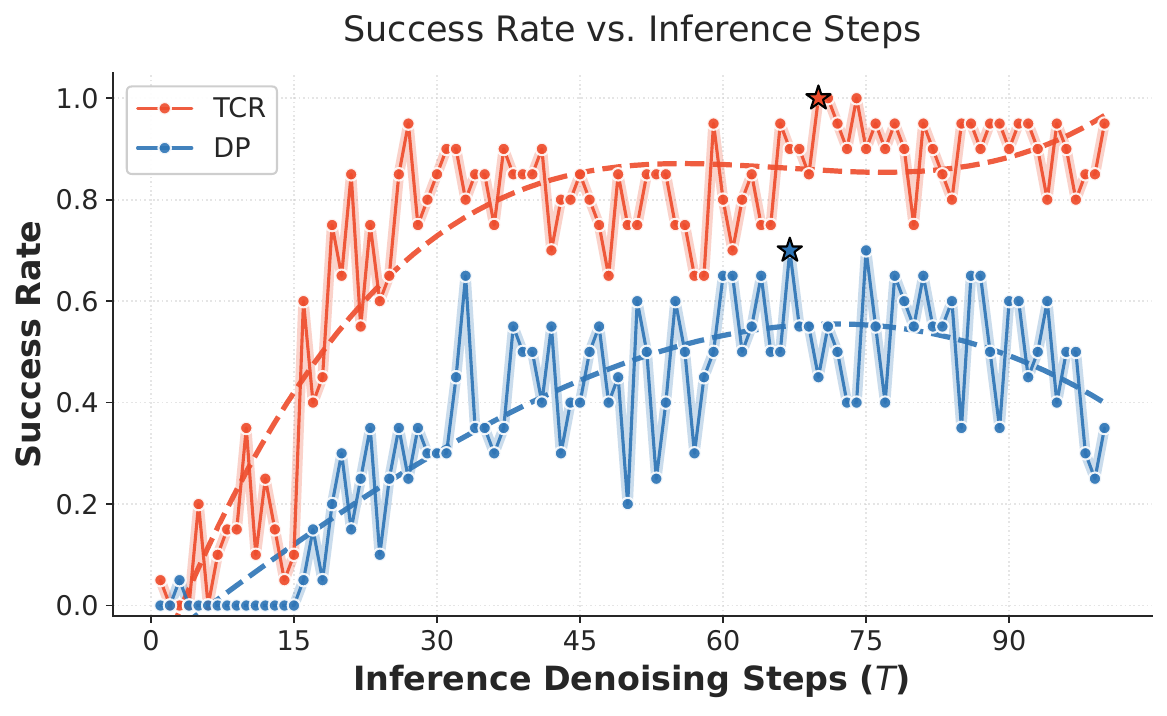}
    \caption{Comparison of policy oscillation before and after applying TCR. The figure illustrates how our method effectively stabilizes the success rate across denoising steps.}
    \label{fig:oscillation_comparison}
\end{figure}
\subsection{Additional Visual Results}
\subsubsection{Policy oscillations}
We first provide additional results on the policy oscillation mitigating effect of our TCR framework within the cube-single  task (Fig. ~\ref{fig:oscillation_comparison}). The results clearly demonstrate that our method effectively stabilizes the success rate across denoising steps, significantly reducing oscillations compared to the baseline diffusion policy. Besides, TCR show a trend of performance increasing with the inference steps.

\subsubsection{Generated Trajectory Visulization}
\begin{figure}[!htbp] %
    \centering
    
    \begin{subfigure}[b]{0.93\textwidth} %
        \centering
        \includegraphics[width=\textwidth]{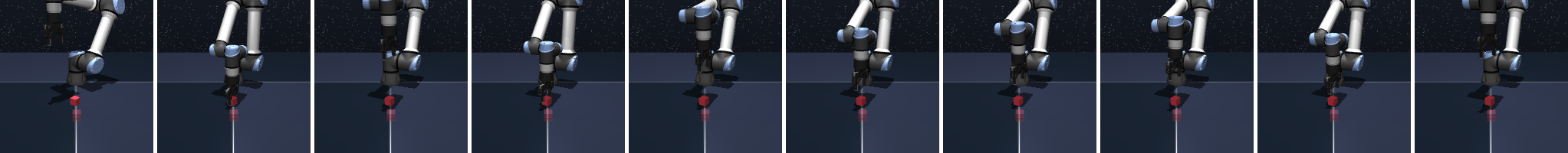}
    \caption{Air Grasping (Standard DP): Due to the instability in the final denoising steps, the end-effector exhibits terminal spatial drift. Although the approach is generally correct, the gripper closes at a misaligned position, resulting in a missed grasp.}
    \label{fig:cube_visual}
    
    \end{subfigure}
    
    \par\bigskip %
    
    \begin{subfigure}[b]{0.93\textwidth}
        \centering
        \includegraphics[width=\textwidth]{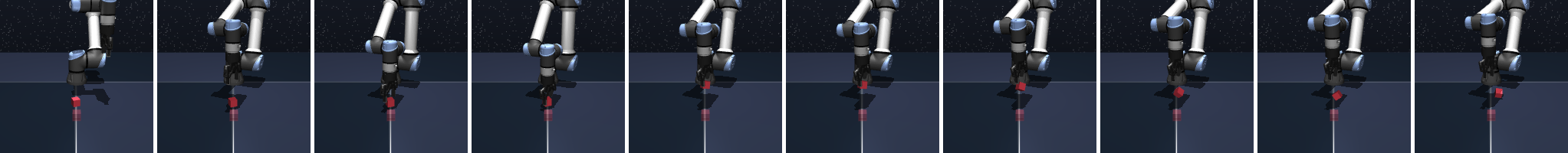}
        \caption{Gripper Oscillation (Standard DP): During the lifting phase, the baseline fails to maintain temporal consistency in the gripper action dimension. The "Leaky Grip" phenomenon  causes the object to slip due to intermittent relaxation.}
        \label{fig:row2}
    \end{subfigure}
    
    \par\bigskip %
    
    \begin{subfigure}[b]{0.93\textwidth}
        \centering
        \includegraphics[width=\textwidth]{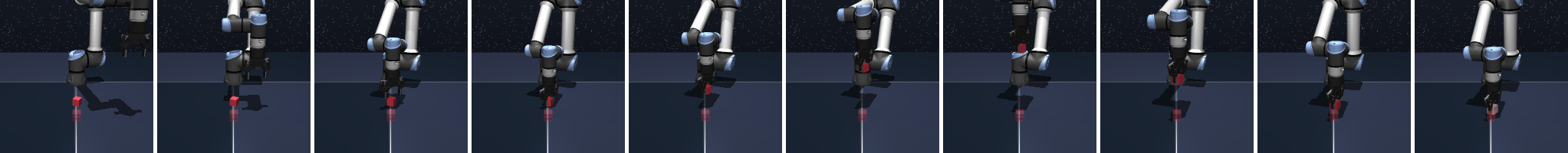}
        \caption{Stabilized Trajectory (Ours - TCR): By rectifying inconsistent predictions, TCR generates a spatially smooth approach and a temporally consistent grasping primitive , ensuring successful manipulation.}
        \label{fig:row3}
    \end{subfigure}
    
    \caption{Qualitative comparison of policy stability on the Cube Single task.}
    \label{fig:og_visual}
\end{figure}

We visualize a successful trajectory generated by our model in Fig.~\ref{fig:og_visual}. 
The filmstrip demonstrates dual deficits in the standard diffusion policy regarding spatial precision and action consistency. As shown in Fig.~\ref{fig:cube_visual} , stochastic noise in the final denoising steps causes terminal spatial drift, resulting in 'Air Grasping' where the end-effector fails to enclose the object. Simultaneously, Fig.~\ref{fig:row2} illustrates gripper command oscillation (the 'Leaky Grip') during the lifting phase, leading to object slippage due to insufficient retention force. In contrast, TCR acts as a spatio-temporal stabilizer by enforcing consistency constraints. It effectively filters out positional jitter to ensure geometric alignment while locking the gripper state to prevent accidental release, thereby significantly boosting manipulation success rates.

\end{document}